\documentclass[10pt,twocolumn,letterpaper]{article}
 
\usepackage[pagenumbers]{cvpr} %

\usepackage{pifont}
\usepackage{multirow}
\usepackage{colortbl}

\newcommand{\heat}[2]{\cellcolor{cvprblue!#1}#2}

\AtEndPreamble{
    \crefname{section}{\S}{\S\S}
    \crefname{subsection}{\S}{\S\S}
    \crefname{subsubsection}{\S}{\S\S}
}

\usepackage{bbm}

\usepackage[scale=0.86]{FiraMono}
\newcommand{\method}{{Caladan}}

\definecolor{cvprblue}{rgb}{0.21,0.49,0.74}
\usepackage[pagebackref,breaklinks,colorlinks,allcolors=cvprblue]{hyperref}

\def\paperID{28460} %
\def\confName{CVPR}
\def\confYear{2027}

\title{\method: Multimodal 3D World Generation} %

\author{
    Amogh Joshi\textsuperscript{\rm 1},\;
    Julian Ost\textsuperscript{\rm 1},\;
    Felix Heide\textsuperscript{\rm 1, 2}
    \\ \\
    \textsuperscript{\rm 1}Princeton University \quad \textsuperscript{\rm 2}Torc Robotics 
}

\begin{document}
\twocolumn[{%
\renewcommand\twocolumn[1][]{#1}%
\maketitle
\begin{center}
    \centering
    \captionsetup{type=figure}
    \vspace{-5mm}
    \includegraphics[width=\linewidth]{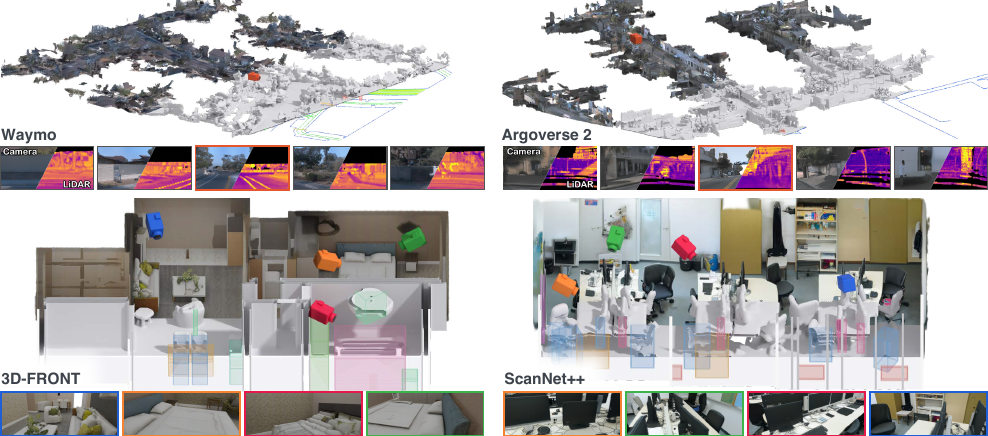}
    \vspace{-2mm}
    \captionof{figure}{\textbf{\method} generates multimodal 3D worlds for robot sensor simulation. It bridges 3D generation with native sensor rendering to produce causal 3D worlds which can be rendered into RGB and LIDAR observations, across diverse indoor and outdoor data domains.}
    \label{fig:teaser}
\end{center}

}]
\begin{abstract}
Realistic 3D world simulation is essential for scalable, closed-loop robot learning.
We present~\method, a multimodal 3D world generator which unifies 3D generation and native sensor rendering in unbounded environments.
\method~generates a coarse scene representation composed of geometry and sensor attributes via latent-free flow matching, then lifts this into 3D Gaussians in a single feed-forward pass, trained adversarially in the union of all sensor domains.
The resulting representation supports photorealistic camera and LiDAR rendering with view-dependent intensity and ray-drop.
\method~performs controllable generation of unbounded indoor and outdoor environments across multiple data modalities.
By jointly generating scene structure and sensor appearance, \method~addresses fundamental limitations of existing approaches that recover appearance through inverse rendering, generate observations exclusively in sensor space, or decouple 3D geometry generation from sensor rendering.
Experiments on real-world indoor and outdoor datasets show that~\method~outperforms conditional scene generators and dedicated LiDAR generators across image and LiDAR metrics, approaches multi-camera video models in realism with higher geometric consistency, and generates scenes up to an order of magnitude faster. For more, see~\url{https://light.princeton.edu/caladan}.

\end{abstract}
    
\vspace{-6mm}
\section{Introduction}
\label{sec:intro}
Simulation lets autonomous robots be trained and tested at scale, but only as well as its virtual worlds allow.
These worlds must be realistic enough that simulated sensor data matches real captures, and diverse enough to span the multimodality of real environments.
Large-scale robotics and driving datasets~\cite{geiger2012kitti,sun2020wod,wilson2023argoverse,khazatsky2024droid,choghari2026fineart,abc2026} have driven substantial progress toward building them, yet scaling beyond these datasets remains prohibitively expensive to capture and annotate.
Existing methods produce realistic video, geometry, or accurate LiDAR, but never all together (\cref{tab:comparison}), leaving multimodal world generation an open challenge.

Neural reconstruction methods~\cite{chen2025omnire,tonderski2023neurad,hess2025splatad} can turn captured logs into high-fidelity camera and LiDAR simulation, complete with learned LiDAR intensity and ray-drop, and underpin much of today's sensor simulation.
Yet reconstruction is naturally limited by the quantity of real captures.

Generative 3D scene models open the possibility of producing data beyond recorded observations.
Recent works have successively produced higher-fidelity large-scale geometry $\mathcal{M}$ of both indoor and driving environments relevant for robotics tasks~\cite{ren2024xcube,lu2024infinicube,joshi2026worldflow3d,yang2025xscene,meng2024lt3sdlatenttrees3d}.
Nevertheless, $\mathcal{M}$ is merely structural, and does not natively produce realistic appearance.
Currently, the most successful approaches in observation realism directly generate sensor observations.
Image and video generation models produce camera data~\cite{gao2024magicdrivedit,gao2024vista,nvidia2025cosmosworldfoundationmodel}, while LiDAR generators produce range images~\cite{lidar-diffusion,nakashima2024lidar,che2026lidarverse}; some models even generate joint observations $I$~\cite{xie2025x,li2025uniscene,tang2025omnigen}.
While trained on large quantities of observation data, however, these models lack an explicit world behind them, thus suffering in causality, long-horizon consistency, and even multi-view consistency.
Some works use $\mathcal{M}$ as an intermediate representation, but only in service of producing a single sensor: InfiniCube~\cite{lu2024infinicube} lifts 3D Gaussians from a video generated along a single trajectory, inheriting its inconsistencies, while LidarDM~\cite{zyrianov2025lidardm} ray-casts LiDAR from a generated mesh without any camera observations.

Only with recent advances has the direct generation of photorealistic 3D scenes been demonstrated~\cite{vonluetzow2026gaussiangpt}, yet, to obtain photorealistic training targets $\mathcal{G}$, it relies on per-scene reconstruction --- an approach that does not scale beyond curated scenes.
This illustrates the central challenge of 3D scene generation: the most valuable data is also the scarcest.
Image and video data $I$ is easily captured at massive scales and covers the long tail of environments, appearances, and conditions.
Coarse geometry $\mathcal{M}$ still depends on dedicated 3D sensors such as LiDAR, as geometry reconstructed from images alone~\cite{ren2024scube} does not yet reach sufficient fidelity.
$\mathcal{G}$ is the rarest, necessitating high-quality reconstructions of each scene from dense captures.
By extension, with $N$ denoting the number of available scenes,
\begin{equation}
    N_\mathcal{G} \ll N_\mathcal{M} \ll N_I.
    \label{eq:sample_sizes}
\end{equation}
The gap in diversity is even larger, as frames along a single trajectory are highly redundant.
To produce useful simulation data, worlds must be causal and grounded in geometry; however, paired geometry and sensor data $\{(\mathcal{M}, I_{\mathcal{M}})_i\}$ is limited and not representative of the long tail: $I_\mathcal{M} \ll I$.
Methods learning from paired image and 3D data, or from reconstructed 3D targets, are therefore constrained by the smallest and least diverse part of the data.
Scaling photorealistic 3D world generation thus requires learning directly from sensor data, without paired 3D data or per-scene reconstruction.
As summarized in \cref{tab:comparison}, no existing method generates explicit worlds with the fidelity guarantees of 3D, while also enabling high-quality world generation.

We introduce \method, a method for \emph{native multimodal 3D scene generation} that generates 3D Gaussians directly trained on camera and LiDAR sensor characteristics. 
Rendering both modalities, including view-dependent LiDAR intensity and ray-drop, from a shared scene, ensures geometric and cross-modal consistency.
Building on latent-free flow matching through 3D distributions~\cite{joshi2026worldflow3d}, a surface flow first generates a voxelized representation of scene geometry and color $\mathcal{M}$, optionally conditioned on scene layouts $c_L$.
A Gaussian world generator then maps from this representation to multimodal Gaussian scenes $\mathcal{G}$ in a single feed-forward pass, from which both camera images and LiDAR scans are rendered through differentiable camera rasterization and ray tracing.
Our Gaussian generator addresses two major challenges. %
First, geometry admits multiple plausible appearances, making regression on limited paired data prone to averaging. 
We instead introduce per-voxel noise and adversarial supervision from a frozen foundation-model based critic to synthesize realistic detail. 
Second, camera and LiDAR sensors observe the same scene but can produce inconsistent observations, such that a single shared geometry favors one sensor over the other.
We address this with sensor-specific gradient paths, through which LiDAR adapts to the camera Gaussians with its own per-Gaussian offsets, while the camera Gaussians are shaped by the camera losses alone, enabling both photorealistic camera renderings and accurate LiDAR scans from one scene.

\newcommand{\rbad}{\cellcolor{red!15}{\color{red}\ding{55}}}
\newcommand{\rgood}{\cellcolor{green!15}{\color{green!60!black}\ding{51}}}
\newcommand{\runk}{\cellcolor{yellow!25}{\color{orange!80!black}?}}

\newcommand{\rothead}[1]{\makebox[1.60em][r]{\rotatebox[origin=rB]{-28}{\strut #1}}}

\begin{table}[t]
\centering
\footnotesize
\setlength{\tabcolsep}{2pt}
\renewcommand{\arraystretch}{1.05}
\begin{tabular}{@{}l *{10}{c}@{}}
\toprule
& \rothead{InfiniCube~\cite{lu2024infinicube}}
& \rothead{Lyra~2.0~\cite{shen2026lyra2}}
& \rothead{HY-World~2.0~\cite{hyworld2026}}
& \rothead{UniMLVG~\cite{chen2024unimlvg}}
& \rothead{LidarVerse~\cite{che2026lidarverse}}
& \rothead{LidarDM~\cite{zyrianov2025lidardm}}
& \rothead{X-Drive~\cite{xie2025x}}
& \rothead{UniScene~\cite{li2025uniscene}}
& \rothead{Cosmos~3~\cite{nvidia2026cosmos3}}
& \rothead{\textbf{\method}} \\
\midrule
Explicit 3D          & \rgood & \rgood & \rgood & \rbad  & \rbad  & \rgood & \rbad  & \rbad  & \rbad  & \rgood \\
Native 3D appearance & \rbad  & \rbad  & \rbad  & \rbad  & \rbad  & \rbad  & \rbad  & \rbad  & \rbad  & \rgood \\
Camera               & \rgood & \rgood & \rgood & \rgood & \rbad  & \rbad  & \rgood & \rgood & \rgood & \rgood \\
LiDAR                & \rbad  & \rbad  & \rbad  & \rbad  & \rgood & \rgood & \rgood & \rgood & \rgood & \rgood \\
\rotatebox[origin=c]{180}{$\Lsh$}\,Intensity + ray-drop & \rbad  & \rbad  & \rbad  & \rbad  & \rbad  & \rgood & \rbad  & \rgood & \rgood & \rgood \\
\bottomrule
\end{tabular}
\caption{\textbf{Summary of related methods.} Only~\method~generates novel, explicit 3D scenes with native 3D appearance that render both camera and LiDAR with full sensor-specific properties.}
\label{tab:comparison}
\vspace{-2em}
\end{table}

We validate \method~on real-world indoor (ScanNet++~\cite{yeshwanth2023scannet}) and outdoor (Waymo Open Dataset~\cite{sun2020wod}) scenes.
Rendering camera and LiDAR from a single explicit scene,~\method~reduces FID by 57\% indoors and 69\% outdoors over conditional scene generators, approaches the image and video realism of multi-camera video models while exceeding them in multi-view consistency, improves LiDAR fidelity over dedicated LiDAR generators by $2.6\times$ in FRD and $4\times$ in MMD, and generates scenes over $10\times$ faster (\cref{tab:gen_indoor,tab:gen_outdoor}).

We summarize our contributions as follows:
\begin{itemize}
    \item We introduce~\method, which generates explicit 3D scenes with native 3D appearance, from which both camera images and LiDAR scans with intensity and ray-drop are rendered: to our knowledge, the first of its kind.
    \item We propose a latent-free, stochastic Gaussian generator trained through differentiable camera and LiDAR rendering with a foundation-model critic, and with sensor-specific gradient paths that reconcile both sensors within one scene with minimal cost to camera fidelity.
    \item We validate~\method~on indoor and outdoor datasets, improving camera fidelity over 3D scene generators and LiDAR fidelity over dedicated LiDAR generators, and approaching the realism of multi-camera video models with higher multi-view consistency, at up to an order of magnitude lower generation time.
\end{itemize}

\section{Related Work}
\label{sec:related}

\begin{figure*}[t]
    \centering
    \includegraphics[width=\textwidth]{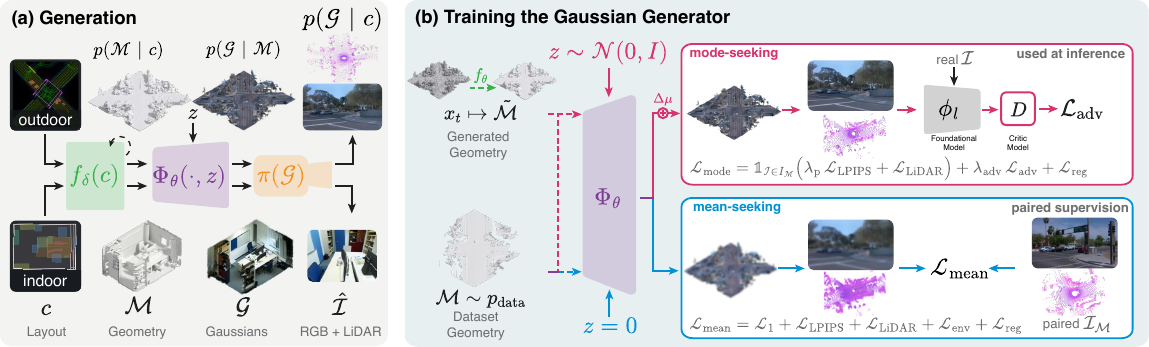}
    \vspace{-5mm}
    \caption{\textbf{\method}~generates multimodal 3D worlds by first sampling a geometric scene representation $\mathcal{M}$ from a structure prior $p(\mathcal{M}\,|\,c)$, and then generating renderable 3D Gaussians $\mathcal{G}$ from it with $p(\mathcal{G}\,|\,\mathcal{M})$. The $\mathcal{M}$-generator models this prior with latent-free flows on voxelized captures, controlled by a scene layout and scene attributes (\cref{sec:geom-rep}). The stochastic $\mathcal{G}$-generator generates the Gaussians from $\mathcal{M}$ and injected noise $\mathbf{z}$, from which camera images and LiDAR scans are rendered (\cref{sec:representation}, \cref{sec:gaussian-generator}). It is trained along a mean-seeking path ($\mathbf{z}=\mathbf{0}$) with paired losses, and a mode-seeking path ($\mathbf{z}\sim\mathcal{N}(\mathbf{0},\mathbf{I})$) with an adversarial critic that pulls its renderings onto the support of real observations, on both captured and generated structures.}
    \vspace{-1em}
    \label{fig:method}
\end{figure*}

\paragraph{Multimodal Sensor Reconstruction.}
Neural scene representations~\cite{mildenhall2021nerf,kerbl3Dgaussians} have successfully reconstructed captured driving logs into photorealistic simulators~\cite{ost2021neural,yan2024street,fischer2024dynamic,chen2025omnire}.
Simulators such as UniSim~\cite{yang2023unisim}, NeuRAD~\cite{tonderski2023neurad}, SplatAD~\cite{hess2025splatad}, and SimULi~\cite{turki2026simuli} additionally render LiDAR, modeling return intensity and ray-drop, and XSIM~\cite{patakin2026unified} unifies camera and LiDAR range rendering in a single representation.
Feed-forward reconstruction methods~\cite{ren2024scube,yang2025storm,nvidia2026instantnurec} can amortize the per-scene optimization procedure, but at the cost of expressiveness and discarding multimodality.
All of these methods, moreover, reconstruct real captures, so only environments that have already been captured can be simulated.

\paragraph{Video World Models.}
Diffusion~\cite{ho2020denoising,rombach2022high,podell2023sdxl,dit} and flow matching~\cite{lipman2022flow} models trained on internet-scale data have enabled photorealistic image and video generation~\cite{ho2022video,blattmann2023stablevideo,yang2024cogvideox,wan2025wan}.
Given camera control, they increasingly act as video world models~\cite{ren2025gen3c,team2025aether,nvidia2025cosmosworldfoundationmodel,nvidia2026cosmos3}.
In driving, video models~\cite{gao2023magicdrive,gao2024magicdrivedit,gao2024vista,wang2023drivedreamer,chen2024unimlvg,nvidia2026cosmos3} condition on maps to synthesize controllable multi-camera footage.
Several hybrid approaches further lift explicit 3D from generated videos, either along a driving trajectory~\cite{lu2024infinicube,yang2025xscene,gao2024magicdrive3d,lu2023wovogen} or as explorable worlds~\cite{yu2024wonderjourney,yu2024wonderworld,shen2026lyra2,hyworld2026,yang2025matrix3d}.
These models scale with image data, but their consistency across views and time is learned and thus \textit{not} guaranteed; furthermore, lifted scenes inherit the inconsistencies of the generated video.

\paragraph{3D Scene Generation.}
Scene-scale generators synthesize large, unbounded indoor and outdoor geometry $\mathcal{M}$ through sparse voxel hierarchies~\cite{ren2024xcube}, latent tri-planes and trees~\cite{wu2024blockfusion,meng2024lt3sdlatenttrees3d,lee2025nuiscene}, block-wise extension~\cite{worldgrow2025,engstler2025syncity,chen2025trellisworld}, or latent-free flows through hierarchical 3D distributions~\cite{joshi2026worldflow3d}.
However, such methods exclusively generate geometry $\mathcal{M}$, or borrow appearance from 2D generative models in a post-hoc optimization procedure~\cite{lsd3d}.
Methods that generate Gaussian scenes more directly~\cite{xie2025gaussiancity,vonluetzow2026gaussiangpt,zhu2026worldsplat,dahmani2026sem,roessle2024l3dg} remain camera-only, and several learn from reconstructed 3D targets $\mathcal{G}$~\cite{vonluetzow2026gaussiangpt,roessle2024l3dg}, the scarcest data in~\cref{eq:sample_sizes}.
3D-aware GANs~\cite{eg3d,scenedreamer,xie2024citydreamer,yang2023urbangiraffe} instead learn 3D generation from unpaired images through differentiable rendering and scale with $I$, but struggle with instabilities. %

\paragraph{Multimodal Generative Models.}
LiDAR generators~\cite{lidar-diffusion,nakashima2024lidar,nakashima2025fast,che2026lidarverse,liu2026l3dr} synthesize range images or points, and LidarDM~\cite{zyrianov2025lidardm} ray-casts LiDAR from a generated mesh, yet without camera observations.
Joint generators~\cite{xie2025x,li2025uniscene,guo2025genesis,zhang2024bevworld,wu2024holodrive,nvidia2026cosmos3} produce both modalities, either through separate per-sensor branches conditioned on a shared layout or occupancy, or by decoding both from a learned latent; OmniGen~\cite{tang2025omnigen} further renders LiDAR intensity and ray-drop alongside multi-view images from a shared implicit BEV latent.
Without an explicit scene, these models must learn cross-sensor consistency from paired camera--LiDAR logs, which are scarcer still than the data in~\cref{eq:sample_sizes}.

\section{\method}
\label{sec:method}

We model realistic, multimodal world generation as the problem of learning a distribution $p(\mathcal{G} \,|\, c)$ over a collection of high-fidelity 3D worlds $\mathcal{G}$ from which sensor observations are rendered, with a conditioning signal $c$.
Conditionally learning $p(\mathcal{G} \,|\, c)$ directly is infeasible, as $\mathcal{G}$ is scarce and low-fidelity.
Nevertheless, there exist sparser geometric samples $\mathcal{M}$ of each $\mathcal{G}$, which can be obtained more efficiently through sparse 3D scans~\cite{nuscenes,sun2020wod,wilson2023argoverse,yeshwanth2023scannet,dai2017oldscannet} or reconstruction approaches~\cite{schoenberger2016sfm,schoenberger2016mvs,pan2024glomap,wang2025vggt,lin2025da3,wang2025pi3} from observations $I$, making $p(\mathcal{M} \,|\, c)$ feasible.
We therefore factorize $p(\mathcal{G} \,|\, c)$ into a geometric scene representation $\mathcal{M}$, and the renderable scene representation $\mathcal{G}$ generated from it

\begin{equation}
    p(\mathcal{G} \,|\, c) = \int p(\mathcal{G} \,|\, \mathcal{M})\, p(\mathcal{M} \,|\, c)\; \mathrm{d}\mathcal{M}.
    \label{eq:factorization}
\end{equation}
The structure prior $p(\mathcal{M} \,|\, c)$ is learned in 3D, where flow models generate unbounded, controllable geometry and color from voxelized captures.
Then, $p(\mathcal{G} \,|\, \mathcal{M})$ is constrained by the geometry, using it as a structural prior upon which it adds realistic, renderable detail.
\vspace{-1mm}

\subsection{Geometric Scene \texorpdfstring{$\mathcal{M}$}~-Generator}
\label{sec:geom-rep}
The structure $\mathcal{M} = \{D, C\}$ consists of (1) a truncated unsigned distance field (TUDF) $D$, whose zero-level set is the scene surface, and optionally (2) a sparse volume $C$ of sensor attributes at the surface, namely RGB color and LiDAR intensity.
Generation is controlled by $c = (c_L, c_A, c_S)$: a vectorized layout $c_L$ of polylines for structural boundaries and bounding boxes for objects; discrete scene attributes $c_A$; and a scalar micro-condition~\cite{podell2023sdxl,ren2024xcube} $c_S$ describing a global statistic of the structure, such as its height or the fraction of occupied voxels.
We model $p(\mathcal{M} \,|\, c)$ as a hierarchy of conditional flows $f_{\delta,i}$ at decreasing voxel sizes $s_i$, using two levels: a coarse $\mathcal{M}_0 = \{D_{s_0}\}$ generated from noise is refined into $\mathcal{M}_1 = \{D_{s_1}, C\}$, with $s_1 \leqslant s_0$,
\begin{equation}
    p( \mathcal{M}_1 \,|\, c ) = \int p_1(\mathcal{M}_1 \,|\, \mathcal{M}_0, c)\; p_0(\mathcal{M}_0 \,|\, c)\; \mathrm{d}\mathcal{M}_0.
    \label{eq:structure_prior}
\end{equation}
The final voxel size $s_\mathcal{M} = s_1$ sets the resolution of $\mathcal{M} = \mathcal{M}_1$, the input to the Gaussian generator $\Phi_\theta$~(\cref{sec:gaussian-generator}).
Unbounded scenes are generated chunk-wise with the feather weighting of WorldFlow3D~\cite{joshi2026worldflow3d}.
\vspace{-2mm}

\paragraph{Guidance.}
We sample the coarse flow $f_\delta$ with a combination of three guidance terms: classifier-free guidance~\cite{cfg} on the condition $c$, guidance on the micro-condition $c_S$, and autoguidance~\cite{Karras2024autoguidance} with a less-trained checkpoint $f_{\delta'}$ of the same model as the weak model.
The micro-condition $c_S$ is dropped independently during training, such that the flow also models $f_\delta(x_t, c_{\setminus S})$ without it, and is constant at sampling time.
Each term is added separately at sample $x_t$ as
\begin{equation}
    \begin{split}
    \hat{f} = f_\delta(x_t, c) &+ (w_c - 1)\big(f_\delta(x_t, c_{\setminus S}) - f_\delta(x_t, \varnothing)\big) \\
    &+ (w_S - 1)\big(f_\delta(x_t, c) - f_\delta(x_t, c_{\setminus S})\big) \\
    &+ (w_a - 1)\big(f_\delta(x_t, c) - f_{\delta'}(x_t, c)\big),
    \end{split}
    \label{eq:guidance}
\end{equation}
where $w_c$, $w_S$ and $w_a$ are the classifier-free, micro-condition, and autoguidance scales, and $\varnothing$ denotes the null condition.
Autoguidance is most useful for unconditional generation, which we show in the Supplementary Material.
    
\subsection{Multimodal Gaussian Scene Representation}
\label{sec:representation}
We represent $\mathcal{G}$ as a single set of 3D Gaussians representing consistent RGB and LiDAR appearance.

\paragraph{Gaussian Scene Parameterization.}
Each scene is a set $\mathcal{G} = \{(\boldsymbol{\mu}, \boldsymbol{\Sigma}, \sigma, \mathbf{c}, \mathcal{P})\}$ of 3D Gaussians~\cite{kerbl3Dgaussians}, with, according to standard convention, mean $\boldsymbol{\mu}$, covariance $\boldsymbol{\Sigma} = \mathbf{R}\mathbf{S}\mathbf{S}^\top\mathbf{R}^\top$ defined by scale $\mathbf{S}$ and rotation $\mathbf{R}$, opacity $\sigma$, and color $\mathbf{c}$.
We further attach to each Gaussian LiDAR properties $\mathcal{P} = (\zeta, \beta, \Delta\boldsymbol{\mu}, \Delta\sigma)$, to make scenes observable to LiDAR sensor renderers, where $\zeta$ and $\beta$ are modeled by degree-2 spherical harmonics (SH) for the logits of return intensity and ray-drop, evaluated along the ray direction $\mathbf{d}$.
$\Delta\boldsymbol{\mu}$ and $\Delta\sigma$ are LiDAR-only offsets to the position and opacity of each Gaussian, described below.
\vspace{-3mm}

\paragraph{Gaussian Scene Rendering.}
Cameras produce RGB images by rasterizing the Gaussians as in~\cite{kerbl3Dgaussians}.
In contrast, LiDAR uses ray-tracing on the same Gaussians along each sensor beam~\cite{loccoz20243dgrt}.
We denote $\pi$ as a generic rendering operator.
While both modalities observe the same scene, their sensors can produce inconsistent observations, causing a shared representation to favor one modality over the other, as observed in multimodal 3D reconstruction~\cite{turki2026simuli}.
We thus use the LiDAR offsets $(\Delta\boldsymbol{\mu}, \Delta\sigma)$ as
\begin{equation}
    \tilde{\boldsymbol{\mu}} = \boldsymbol{\mu} + \Delta\boldsymbol{\mu}, \qquad
    \tilde{\sigma} = \operatorname{sigmoid}\!\big(\!\operatorname{logit}(\sigma) + \Delta\sigma\big),
    \label{eq:lidar_offsets}
\end{equation}
with $\Delta\boldsymbol{\mu}$ anchored to the same voxel as the respective camera Gaussian per axis.
Traced Gaussians are then alpha-composited across depth, intensity and ray-drop probability logits along the beam.
The probability that a beam returns no signal is calculated as
\begin{equation}
    P_\text{drop} = T + (1 - T)\operatorname{sigmoid}(v)\text{,}
\end{equation}
where $T$ is the remaining transmittance of the beam and $v$ its composited ray-drop logit.
A beam thus returns nothing in one of two cases: either it leaves the scene through free space, or the surface it hits drops the return.
At inference, each return is drawn from $\operatorname{Bernoulli}(1 - P_\text{drop})$.

\subsection{Stochastic Gaussian World \texorpdfstring{$\mathcal{G}$}~-Generator}
\label{sec:gaussian-generator}
The geometric structure $\mathcal{M}$, with scale $s_{\mathcal{M}}$, does not uniquely determine the appearance of a scene at the finer representation level $s_{\mathcal{G}}$ at which the sensors observe it.
This is because geometry is consistent with several distinct appearances --- e.g., a road surface with or without markings, or a fa\c{c}ade of brick or plaster --- such that $p(\mathcal{G} \,|\, \mathcal{M})$ contains multiple modes.
A generator trained solely with paired reconstruction losses would only recover its mean, a blurred average of all appearances consistent with its geometry but matching no real capture, thus lying outside the support of $\mathcal{G}$.
We design a \textit{stochastic} Gaussian scene generator that maps from a geometric prior $\mathcal{M}$ and injected noise $\mathbf{z}$ to a set of 3D Gaussians,
\begin{equation}
    \mathcal{G} = \Phi_\theta(\mathcal{M}, \mathbf{z}).
    \label{eq:generator}
\end{equation}
The noise separates two paths through the same network.
The \textit{mean-seeking} path generates over $\mathbf{z} = \mathbf{0}$, and is trained to recover the geometry-conditional mean.
The \textit{mode-seeking} path generates over $\mathbf{z} \sim \mathcal{N}(\mathbf{0}, \mathbf{I})$, and is trained to land on the support of $p(\mathcal{G} \,|\, \mathcal{M})$ rather than its mean.
Both paths share the same weights, so the mode-seeking path inherits the structure that the mean-seeking path learns, while remaining free to commit to a single sharp outcome where the geometry leaves appearance open.
At inference,~\method~uses the mode-seeking path.

\paragraph{Adversarial Losses.}
Paired losses cannot supply sensor detail between $s_{\mathcal{M}}$ and $s_{\mathcal{G}}$, which the geometry leaves undetermined.
We supervise this detail on the mode-seeking path with an adversarial critic on sensor renderings $I = \pi \left( \mathcal{G} \right)$, which pulls them onto the distribution of real observations.
The critic operates on the features of a frozen foundation model~\cite{siméoni2025dinov3,zhang2026utonia}, which are pretrained on image and point cloud corpora $I$ and give the critic a notion of realistic texture and structure that few paired scenes cannot provide.
To judge realism at multiple levels of abstraction and scale, we attach a lightweight per-patch head $h_{l,r}$ to each combination of backbone layer $l \in \mathcal{S}$ and input resolution $r \in \mathcal{R}$, and score a sensor observation $I$ per head as the mean over its patch tokens $p$,
\begin{equation}
    \mathcal{D}_{l,r}(I) = \operatorname{mean}_p\, h_{l,r}\big(\phi_l(I_r)\big)_p,
    \label{eq:critic}
\end{equation}
where $\phi_l$ denotes the patch features of layer $l$ and $I_r$ the image resized to resolution $r$.
With captured images $I$ and renderings $\hat{I}$, we train the critic with a hinge loss on each head, averaged over heads,
\begin{equation}
    \begin{split}
    \mathcal{L}_\mathcal{D} = \frac{1}{|\mathcal{S}|\,|\mathcal{R}|} \sum_{l, r} \Big( &\mathbb{E}\big[\max(0, 1 - \mathcal{D}_{l,r}(I))\big] \\
    + \, &\mathbb{E}\big[\max(0, 1 + \mathcal{D}_{l,r}(\hat{I}))\big] \Big),
    \end{split}
    \label{eq:hinge}
\end{equation}
and the stochastic Gaussian generator with $\mathcal{L}_\text{adv} = -\frac{1}{|\mathcal{S}|\,|\mathcal{R}|} \sum_{l, r} \mathbb{E}\big[\mathcal{D}_{l,r}(\hat{I})\big]$.
We provide more details on the critic design in the Supplementary Material.

\begin{figure*}[t]
    \centering
    \vspace{-2mm}
    \includegraphics[width=\textwidth]{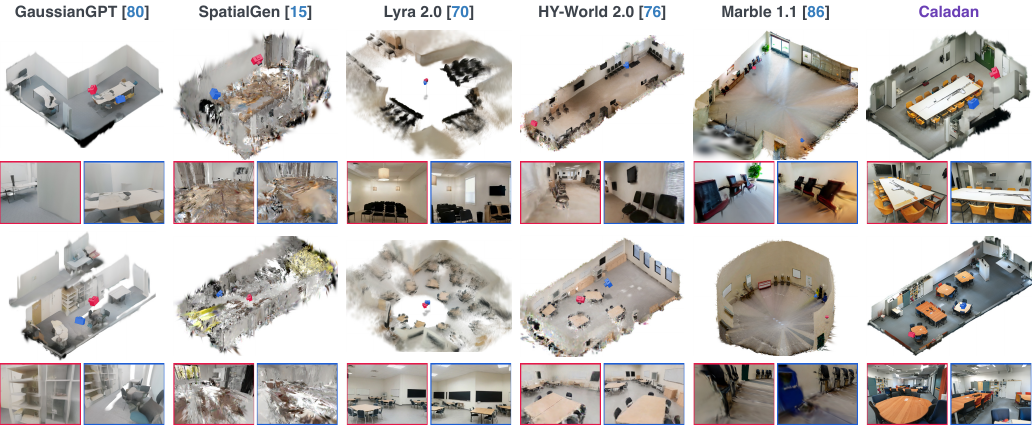}
    \vspace{-4mm}
    \caption{\textbf{Qualitative Indoor World Generation Results} on ScanNet++~\cite{yeshwanth2023scannet}. We compare against competing baselines and showcase isometric views of generated 3D scenes, as well as ground-level camera renders.~\method~is conditioned on the room layout, Marble~\cite{worldlabs2025marble} and SpatialGen~\cite{SpatialGen} on the layout and a text prompt, and HY-World~2.0~\cite{hyworld2026} and Lyra~2.0~\cite{shen2026lyra2} on the text prompt, through the same generated input image; GaussianGPT~\cite{vonluetzow2026gaussiangpt} is unconditional.}
    \label{fig:results_indoor}
    \vspace{-1em}
\end{figure*}

\paragraph{Training on Generated Structure.}
At inference, the stochastic Gaussian generator receives structures from the learned prior $p(\mathcal{M} \,|\, c)$ of \cref{eq:factorization}, rather than captured ones.
For a fraction of training samples, we therefore regenerate a captured structure with the frozen flow $f_{\delta,1}$ from a random intermediate point of its trajectory~\cite{meng2022sdedit}.
As these no longer match the captured sensor data, they are supervised on the mode-seeking path with adversarial loss only.

\paragraph{Gradient Routing.}
To supervise LiDAR without degrading the camera rendering, we route its gradients by path.
LiDAR supervision is paired, and pulls every Gaussian it reaches towards the measured surface.
On the mean-seeking path, this is desired, and $\mathcal{L}_\text{LiDAR}$ shapes the shared Gaussian geometry together with the camera losses.
On the mode-seeking path, this would pull camera Gaussians back towards the mean.
There, LiDAR instead traces the offsets of \cref{eq:lidar_offsets} applied to a detached copy of the camera geometry, $\operatorname{sg}(\boldsymbol{\mu})$ and $\operatorname{sg}(\sigma)$ ($\operatorname{sg}(\cdot)$ denotes stop-gradient).
On both paths, $\Phi$ further predicts $\mathcal{P}$ from a detached copy of its transformer features, so gradients through $\mathcal{P}$ train only the output layer that predicts them.
The mode-seeking camera Gaussians are thus shaped by the camera losses alone, while LiDAR adapts to them through its offsets.

\paragraph{Training Objective.}
Where captured sensor data is available, paired losses ground both paths in the captured scene and determine the content coarser than $s_{\mathcal{M}}$.
On the mean-seeking path, we compare rendered and captured images with an $\mathcal{L}_1$ and a perceptual~\cite{zhang2018perceptual} loss $\mathcal{L}_\text{LPIPS}$, and supervise LiDAR with a loss $\mathcal{L}_\text{LiDAR}$ on return intensity, ray-drop under the Bernoulli return model, and depth.
On the mode-seeking path, we keep only a down-weighted perceptual anchor, without the $\mathcal{L}_1$ term that would pull it back to the mean, and $\mathcal{L}_\text{LiDAR}$ routed as above.
We also allow $\Phi_\theta$ to predict an equirectangular environmental map per scene chunk, which is composited behind the Gaussians along each camera ray and supervised on sky pixels with $\mathcal{L}_\text{env}$, to learn backgrounds such as a sky.
With $\mathbbm{1}_{\mathcal{I}\in I_{\mathcal{M}}}$ indicating samples with paired sensor data, the final objective is 
\begin{subequations}\label{eq:objective}
\begin{align}
    \mathcal{L}_\text{mean} &= \mathcal{L}_1 + \mathcal{L}_\text{LPIPS} + \mathcal{L}_\text{LiDAR} + \mathcal{L}_\text{env} + \mathcal{L}_\text{reg}, \label{eq:objective_mean} \\
    \mathcal{L}_\text{mode} &= \mathbbm{1}_{\mathcal{I}\in I_{\mathcal{M}}}\big(\lambda_\text{p}\,\mathcal{L}_\text{LPIPS} + \mathcal{L}_\text{LiDAR}\big) \notag \\
    &\quad + \lambda_\text{adv}\,\mathcal{L}_\text{adv} + \mathcal{L}_\text{reg}\label{eq:objective_mode}
\end{align}
\end{subequations}
evaluated on the mean-seeking and mode-seeking paths, respectively, where $\lambda_\text{p}$ and $\lambda_\text{adv}$ weight the perceptual anchor and the adversarial loss, and $\mathcal{L}_\text{reg}$ is an opacity sparsity and scale prior on both.
Since adversarial training from the start diverges, we first train $\Phi_\theta$ with the paired losses of the mean-seeking path only, and then enable the mode-seeking path and the critic with a linearly ramped $\lambda_\text{adv}$, followed by $\mathcal{L}_\text{env}$.
We omit the remaining loss weights for clarity, and provide them together with the full schedule in the Supplementary Material.

\begin{table}[!t]
    \renewcommand{\arraystretch}{1.15}
    \centering
    \scriptsize
    \caption{\textbf{Quantitative Evaluation for Indoor Generation} on ScanNet++~\cite{yeshwanth2023scannet} and 3D-FRONT~\cite{3dfront} for~\method~and existing approaches.   We show layout-conditioned generation on ScanNet++ in the first section, and unconditional generation on ScanNet++ and 3D-FRONT in the second and third. We evaluate image realism, the distribution coverage and fidelity of the generated geometry, and the generation time over area. \method~($\mathcal{M}$) denotes the colored generated structure, and~\method~($\mathcal{G}$) the 3D Gaussians generated from it. Cells are shaded by rank within each section. The best results are in \textbf{bold}; second-best are \underline{underlined}.}
    \vspace{-1mm}
    \setlength\tabcolsep{3pt}
    \resizebox{\linewidth}{!}{%
    \begin{tabular}{l l ccc cc c}
        \toprule
        & \multirow{2}{*}{\textbf{Method}}
            & \multicolumn{3}{c}{\textbf{Image}}
            & \multicolumn{2}{c}{\textbf{Geometry}}
            & \textbf{Time} \\
        \cmidrule(lr){3-5}\cmidrule(lr){6-7}\cmidrule(lr){8-8}
        & & FID $\downarrow$ & $\mathrm{FD}_{\textrm{DINOv2}}$ $\downarrow$ & $\mathrm{KD}_{\textrm{DINOv2}}$ $\downarrow$ & COV (\%) $\uparrow$ & MMD $\downarrow$ & s/m$^2$ $\downarrow$ \\
        \midrule
        \multirow{6}{*}{\shortstack[l]{\textbf{ScanNet++}\\ Layout}}
            & SpatialGen~\cite{SpatialGen} & \heat{3}{164.0} & \heat{0}{1363} & \heat{0}{4.034} & \heat{3}{24.6} & \heat{24}{11.41} & \heat{0}{49.7} \\
            & Marble 1.1~\cite{worldlabs2025marble} & \heat{12}{143.8} & \heat{3}{1269} & \heat{3}{3.771} & \heat{0}{4.9} & \heat{0}{18.83} & -- \\
            & HY-World~2.0~\cite{hyworld2026} & \heat{24}{103.1} & \heat{12}{870} & \heat{24}{1.502} & \heat{12}{29.4} & \heat{12}{12.27} & \heat{5}{35.9} \\
            & Lyra~2.0~\cite{shen2026lyra2} & \heat{0}{185.3} & \heat{40}{\underline{695}} & \heat{40}{\underline{1.411}} & \heat{24}{34.0} & \heat{3}{13.99} & \heat{17}{21.6} \\
            & \textbf{\method}~($\mathcal{M}$) & \heat{40}{\underline{59.1}} & \heat{24}{762} & \heat{12}{2.969} & \heat{40}{\underline{45.5}} & \heat{40}{\underline{9.94}} & \heat{60}{\textbf{2.03}} \\
            & \textbf{\method}~($\mathcal{G}$) & \heat{60}{\textbf{44.3}} & \heat{60}{\textbf{318}} & \heat{60}{\textbf{0.496}} & \heat{60}{\textbf{45.8}} & \heat{60}{\textbf{9.23}} & \heat{36}{\underline{2.07}} \\
        \midrule
        \multirow{3}{*}{\shortstack[l]{\textbf{ScanNet++}\\ Uncond.}}
            & GaussianGPT~\cite{vonluetzow2026gaussiangpt} & \heat{17}{\underline{74.8}} & \heat{17}{\underline{1038}} & \heat{17}{\underline{4.366}} & \heat{0}{30.6} & \heat{60}{\textbf{11.37}} & \heat{0}{33.3} \\
            & \textbf{\method}~($\mathcal{M}$) & \heat{0}{91.0} & \heat{0}{1277} & \heat{0}{6.481} & \heat{60}{\textbf{39.2}} & \heat{0}{12.84} & \heat{60}{\textbf{1.37}} \\
            & \textbf{\method}~($\mathcal{G}$) & \heat{60}{\textbf{50.6}} & \heat{60}{\textbf{630}} & \heat{60}{\textbf{1.917}} & \heat{17}{\underline{33.0}} & \heat{17}{\underline{11.92}} & \heat{17}{\underline{1.39}} \\
        \midrule
        \multirow{4}{*}{\shortstack[l]{\textbf{3D-FRONT}\\ Uncond.}}
            & GaussianGPT~\cite{vonluetzow2026gaussiangpt} & \heat{0}{59.3} & \heat{29}{\underline{413}} & \heat{29}{\underline{1.991}} & \heat{29}{\underline{48.0}} & \heat{29}{\underline{9.64}} & \heat{0}{27.3} \\
            & WorldGrow~\cite{worldgrow2025} & \heat{29}{\underline{56.9}} & \heat{0}{571} & \heat{8}{2.340} & \heat{0}{44.3} & \heat{60}{\textbf{9.48}} & \heat{8}{4.74} \\
            & \textbf{\method}~($\mathcal{M}$) & \heat{8}{58.9} & \heat{8}{509} & \heat{0}{2.406} & \heat{60}{\textbf{50.9}} & \heat{0}{12.04} & \heat{60}{\textbf{1.18}} \\
            & \textbf{\method}~($\mathcal{G}$) & \heat{60}{\textbf{55.8}} & \heat{60}{\textbf{405}} & \heat{60}{\textbf{1.795}} & \heat{8}{45.8} & \heat{8}{10.39} & \heat{29}{\underline{1.21}} \\
        \bottomrule
    \end{tabular}}
    \label{tab:gen_indoor}
    \vspace{-1em}
\end{table}

\begin{figure*}[t]
    \centering
    \includegraphics[width=\textwidth]{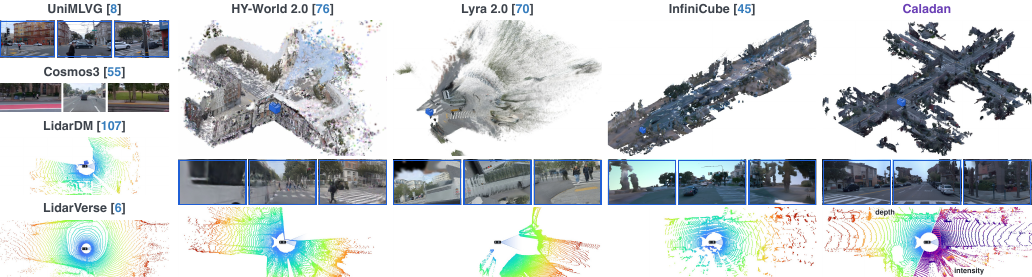}
    \vspace{-3mm}
    \caption{\textbf{Qualitative Outdoor World Generation Results} on the Waymo Open Dataset~\cite{sun2020wod}. We compare against competing baselines and showcase isometric views of generated 3D scenes, as well as camera renders and LiDAR scans from the same scene. The driving video models UniMLVG~\cite{chen2024unimlvg} and Cosmos3~\cite{nvidia2026cosmos3} generate camera observations only, and the LiDAR generators LidarDM~\cite{zyrianov2025lidardm} and LidarVerse~\cite{che2026lidarverse} generate LiDAR scans only, without an explicit 3D scene. \method, InfiniCube~\cite{lu2024infinicube}, and the driving video and LiDAR models are conditioned on the scene layout, while Lyra~2.0~\cite{shen2026lyra2} and HY-World~2.0~\cite{hyworld2026} generate from a single input image. LiDAR of the 3D baselines is ray-cast from their generated geometry.}
    \vspace{-1em}
    \label{fig:results_outdoor}
\end{figure*}

\subsection{Implementation Details}
\label{sec:implementation}
The structure flows $f_{\delta,i}$ model each level with a 3D UNet over the voxel grid that receives the layout and scene conditions as input channels.
The Gaussian generator $\Phi_\theta$ operates directly on the sparse surface voxels of $\mathcal{M}$, without an encoder or latent bottleneck present in latent 3D generators~\cite{xiang2024trellis}.
A windowed sparse transformer %
conditioned on $\mathbf{z}$ predicts a fixed number of Gaussians and their LiDAR properties for each voxel, and a transformer head predicts the environmental map from its pooled features.
During training, half of the samples are generated along the mean-seeking path and half along the mode-seeking path, and half of the mode-seeking samples use generated structure.
We train with AdamW~\cite{Loshchilov_Hutter_2019}, and provide further architecture and training details in the Supplementary Material.

\section{Experiments}
\label{sec:results}

We evaluate~\method~on both indoor and outdoor scene generations, comparing to world generation baselines which generate 3D, sensor observations, or a composition of both. 

\paragraph{Data Domains.}
We evaluate outdoor camera and LiDAR generation on the Waymo Open Dataset~\cite{sun2020wod} and Argoverse~2~\cite{wilson2023argoverse}.
We evaluate indoor generation on the real ScanNet++~\cite{yeshwanth2023scannet}. We also compare to the synthetic 3D-FRONT~\cite{3dfront}, for comparison with prior work.
For all scenes,~\method~generates geometry $\mathcal{M}$ and 3DGS scenes $\mathcal{G}$ with respective LiDAR (for outdoor) and RGB attributes, rendered with each dataset's sensor parameters.

\paragraph{Evaluation Procedure.}
Camera renders are evaluated with FID, and with the kernel ($\text{KD}_{\text{DINOv2}}$) and Fr\'{e}chet ($\text{FD}_{\text{DINOv2}}$) distances of DINOv2 features, as DINOv2 features align more closely with human judgments of realism than Inception features~\cite{stein2023exposing}.
Outdoor video is evaluated with FVD~\cite{unterthiner2019accurategenerativemodelsvideo} on 16-frame clips at 10\,Hz.
We further report JEDi~\cite{luo2025jedi}, the MMD between V-JEPA features of real and generated clips, which is better aligned with human judgments.
Nevertheless, these visual distribution metrics measure appearance and favor per-frame quality~\cite{ge2024contentbiasfrechetvideo}, and do not necessarily reveal whether generated views are geometrically consistent: a property which an explicit 3D world provides by construction.
Hence, we additionally report \emph{video consistency}: the Sampson epipolar error~\cite{Hartley2004} between frames~\cite{kupyn2026epipolargeometryimprovesvideo,hou2026probingcameracontrolvideo} and across cameras (CSE)~\cite{lu2026helloworldpracticalapplicationsgenerative}, and MEt3R~\cite{asim2026met3rmeasuringmultiviewconsistency}.
For LiDAR, we report Fr\'{e}chet distances of RangeNet range-image features (FRD) and of PointNet (FPD) and Utonia~\cite{zhang2026utonia} (FUD) point-cloud features, as well as the Jensen--Shannon divergence (JSD) and maximum mean discrepancy (MMD) between bird's-eye-view occupancy distributions~\cite{lidar-diffusion,nakashima2024lidar}.
We additionally provide a geometric evaluation for indoor scenes, reporting the coverage (COV) and minimum matching distance (MMD) of the generated geometry $\mathcal{M}$ under the Chamfer distance~\cite{lion}.
Finally, we report generation time (on H100 GPUs).

\subsection{Multimodal Generation}
\label{sec:comparisons}

\begin{table*}[t]
    \renewcommand{\arraystretch}{1.15}
    \centering
    \scriptsize
    \caption{\textbf{Quantitative Evaluation for Outdoor Multimodal Generation} on the Waymo Open Dataset~\cite{sun2020wod} for~\method~and existing approaches, grouped by the representation they generate. We evaluate image and video realism, the geometric consistency of generated videos, and LiDAR fidelity on 100 scenes per method. JEDi~\cite{luo2025jedi} is reported $\times 100$; LiDAR BEV MMD $\times 10^{3}$. Camera metrics are computed on frames centre-cropped and resized to $832\times480$ and scored against one pooled set of real Waymo frames (see the supplement). For 3D generators without a LiDAR model, we cast the rays of the real Waymo LiDAR into their generated 3D scene. HY-World~2.0, Lyra~2.0, and Cosmos3-Nano-Transfer-Auto start from the same ChatGPT-generated first frame. -- denotes a modality a method does not produce. Cells are shaded by rank for each metric. The best results are in \textbf{bold}; second-best are \underline{underlined}.}
    \vspace{-1mm}
    \setlength\tabcolsep{2.2pt}
    \resizebox{\textwidth}{!}{%
    \begin{tabular}{l l ccc cc ccc ccccc}
        \toprule
        & \multirow{2}{*}{\textbf{Method}}
            & \multicolumn{5}{c}{\textbf{Camera} · All Cameras}
            & \multicolumn{3}{c}{\textbf{Video Consistency}}
            & \multicolumn{5}{c}{\textbf{LiDAR}} \\
        \cmidrule(lr){3-7}\cmidrule(lr){8-10}\cmidrule(lr){11-15}
        & & FID $\downarrow$ & $\mathrm{KD}_{\textrm{DINOv2}}$ $\downarrow$ & $\mathrm{FD}_{\textrm{DINOv2}}$ $\downarrow$
          & FVD $\downarrow$ & JEDi $\downarrow$
          & Sampson $\downarrow$ & CSE $\downarrow$ & MEt3R $\downarrow$
          & FRD $\downarrow$ & FPD $\downarrow$ & JSD $\downarrow$ & MMD $\downarrow$ & FUD $\downarrow$ \\
        \midrule
        \multirow{3}{*}{\shortstack[l]{\textbf{Camera}\\ 3DGS}}
            & InfiniCube~\cite{lu2024infinicube}
                & \heat{3}{110.0} & \heat{0}{6.70} & \heat{0}{1747} & \heat{12}{331} & \heat{24}{0.605}
                & \heat{60}{\textbf{0.25}} & \heat{36}{\underline{0.43}} & \heat{40}{\underline{0.114}}
                & \heat{40}{\underline{1008}} & \heat{12}{790} & \heat{12}{0.192} & \heat{24}{1.51} & \heat{40}{\underline{87.9}} \\
            & Lyra~2.0 (3DGS)~\cite{shen2026lyra2}
                & \heat{12}{87.3} & \heat{12}{3.89} & \heat{12}{1308} & \heat{24}{259} & \heat{12}{0.920}
                & \heat{60}{\textbf{0.25}} & \heat{5}{6.03} & \heat{3}{0.134}
                & \heat{0}{2432} & \heat{24}{710} & \heat{0}{0.262} & \heat{0}{4.58} & \heat{3}{113.0} \\
            & HY-World~2.0~\cite{hyworld2026}
                & \heat{0}{147.9} & \heat{3}{4.10} & \heat{3}{1578} & \heat{0}{553} & \heat{0}{1.458}
                & \heat{12}{\underline{0.27}} & \heat{17}{3.37} & \heat{0}{0.232}
                & \heat{24}{1631} & \heat{0}{1336} & \heat{24}{0.170} & \heat{3}{3.00} & \heat{0}{139.0} \\
        \midrule
        \multirow{2}{*}{\shortstack[l]{\textbf{Camera}\\ Video}}
            & Cosmos3-Nano-Transfer-Auto~\cite{nvidia2026cosmos3}
                & \heat{24}{79.0} & \heat{24}{2.90} & \heat{24}{957} & \heat{3}{337} & \heat{3}{1.013}
                & \heat{0}{0.64} & -- & \heat{12}{0.133}
                & -- & -- & -- & -- & -- \\
            & UniMLVG~\cite{chen2024unimlvg}
                & \heat{60}{\textbf{26.2}} & \heat{40}{\underline{1.08}} & \heat{60}{\textbf{414}} & \heat{60}{\textbf{104}} & \heat{40}{\underline{0.278}}
                & \heat{3}{0.63} & \heat{0}{6.66} & \heat{24}{0.120}
                & -- & -- & -- & -- & -- \\
        \midrule
        \multirow{2}{*}{\textbf{LiDAR}}
            & LidarDM~\cite{zyrianov2025lidardm}
                & -- & -- & -- & -- & --
                & -- & -- & --
                & \heat{3}{1795} & \heat{3}{1076} & \heat{40}{\underline{0.119}} & \heat{40}{\underline{0.637}} & \heat{12}{106.7} \\
            & LidarVerse~\cite{che2026lidarverse}
                & -- & -- & -- & -- & --
                & -- & -- & --
                & \heat{12}{1734} & \heat{40}{\underline{123}} & \heat{3}{0.206} & \heat{12}{2.73} & \heat{24}{104.6} \\
        \midrule
        \textbf{Multimodal}
            & \textbf{\method}
                & \heat{40}{\underline{27.4}} & \heat{60}{\textbf{1.07}} & \heat{40}{\underline{460}} & \heat{40}{\underline{127}} & \heat{60}{\textbf{0.237}}
                & \heat{60}{\textbf{0.25}} & \heat{60}{\textbf{0.26}} & \heat{60}{\textbf{0.096}}
                & \heat{60}{\textbf{670}} & \heat{60}{\textbf{37.3}} & \heat{60}{\textbf{0.068}} & \heat{60}{\textbf{0.161}} & \heat{60}{\textbf{25.3}} \\
        \bottomrule
    \end{tabular}}
    \label{tab:gen_outdoor}
    \vspace{-1em}
\end{table*}

\begin{figure}[t]
  \centering
  \includegraphics[width=\linewidth]{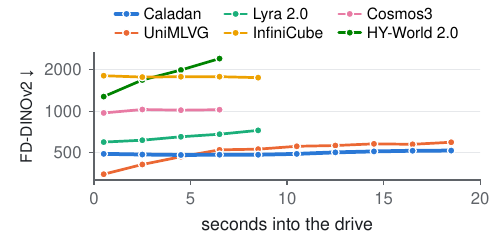}
  \caption{\textbf{Quality over drive time} for all cameras on Waymo~\cite{sun2020wod}. $\mathrm{FD}_{\textrm{DINOv2}}$ ($\downarrow$, log scale) of each 1\,s slice of the drive against one pooled real-Waymo reference. Most baselines stop generating after 8--10\,s. UniMLVG drifts steadily away from real footage, while \method{} holds steady over the full 20\,s.}
  \label{fig:horizon}
\end{figure}

\paragraph{Indoor Scene Generation.}
We compare against six generators of 3D Gaussian scenes in~\cref{tab:gen_indoor} and~\cref{fig:results_indoor}, and describe them in detail in the Supplementary Material.
On layout-conditioned ScanNet++, baselines are conditioned as described in~\cref{fig:results_indoor}.
For unconditional generation, we compare against the autoregressive GaussianGPT~\cite{vonluetzow2026gaussiangpt} on ScanNet++ and 3D-FRONT, and the block-wise WorldGrow~\cite{worldgrow2025} on 3D-FRONT.
For~\method, we evaluate both the colored geometric structure $\mathcal{M}$ and the 3D Gaussians $\mathcal{G}$ generated from this $\mathcal{M}$ via $p(\mathcal{G}\,|\,\mathcal{M})$.
On the real ScanNet++ scenes,~\method~($\mathcal{G}$) outperforms all baselines in every image metric (FID, $\mathrm{KD}_{\textrm{DINOv2}}$, $\mathrm{FD}_{\textrm{DINOv2}}$), and covers the real scene distribution more fully (COV).
Furthermore,~\method~generates scenes \emph{up to an order of magnitude faster} than all baselines. Comparing~\method's performance with $\mathcal{M}$ and $\mathcal{G}$ underscores the importance of $\Phi_\theta$, and how geometric structure alone does not determine appearance.
On the synthetic 3D-FRONT, this gain is much smaller, consistent with synthetic surfaces carrying little realistic texture.
There,~\method~($\mathcal{G}$) achieves the best image quality, while the baselines remain competitive in geometric fidelity, a result of its simplified scene structure.
Qualitatively,~\method~generates coherent scenes with high-fidelity camera renders, outperforming other methods in respective fidelity, high-frequency detail, and 3D coherence.

\paragraph{Outdoor Scene Generation.}
We evaluate multimodal RGB and LiDAR simulation with~\method~on the Waymo Open Dataset~\cite{sun2020wod}.
We compare to 3D Gaussian scene generators InfiniCube~\cite{lu2024infinicube}, Lyra~2.0~\cite{shen2026lyra2}, and HY-World~2.0~\cite{hyworld2026}, the multi-camera driving video models Cosmos3-Nano-Transfer-Auto~\cite{nvidia2026cosmos3} and UniMLVG~\cite{chen2024unimlvg}, and the dedicated LiDAR generators LidarDM~\cite{zyrianov2025lidardm} and LidarVerse~\cite{che2026lidarverse}; evaluating single-sensor generation methods only on that sensor.\footnote{X-Drive~\cite{xie2025x} releases no checkpoints, and UniScene~\cite{li2025uniscene} supports only nuScenes~\cite{nuscenes}. Cosmos LiDAR is in a proprietary output format.}
\method~achieves the best result in every LiDAR metric by a heavy margin, and driving videos are also the most geometrically consistent across cameras and in 3D (CSE, MEt3R).
In image and video realism, the multi-camera video model UniMLVG, which generates camera observations directly without 3D, achieves the best FID, $\mathrm{FD}_{\textrm{DINOv2}}$, and FVD.
\method~follows closely in all three, ahead of every other method, and achieves the best $\mathrm{KD}_{\textrm{DINOv2}}$ overall.
\method~renders both sensors from \emph{one explicit 3D scene}, so that its camera and LiDAR observations are consistent by construction.
Thus, over the course of a drive, while most baselines stop generating after 8--10\,s and UniMLVG drifts steadily away from real footage,~\method~holds its image quality over the full 20\,s (\cref{fig:horizon}).

\begin{table}[!t]
    \renewcommand{\arraystretch}{1.2}
    \centering
    \scriptsize
    \caption{\textbf{Ablations} of~\method~on the Waymo Open Dataset~\cite{sun2020wod}. We report camera image and video fidelity ($\mathrm{FD}_{\textrm{DINOv2}}$, FVD) over all cameras and LiDAR generation fidelity (FRD, FUD). The~\method~reference is trained alongside the ablations with the same shorter schedule, so its numbers differ slightly from the full model in~\cref{tab:gen_outdoor}.}
    \vspace{-1mm}
    \setlength\tabcolsep{6pt}
    \begin{tabular}{l cc cc}
        \toprule
        & \multicolumn{2}{c}{\textbf{Camera}} & \multicolumn{2}{c}{\textbf{LiDAR}} \\
        \cmidrule(lr){2-3}\cmidrule(lr){4-5}
        \textbf{Variant} & $\mathrm{FD}_{\textrm{DINOv2}}$ $\downarrow$ & FVD $\downarrow$ & FRD $\downarrow$ & FUD $\downarrow$ \\
        \midrule
        w/o adversarial critic & 1178 & 203 & 659 & 30.2 \\
        w/o LiDAR offsets & 487 & 121 & 729 & 53.2 \\
        \midrule
        \textbf{\method} & 510 & 140 & 667 & 30.6 \\
        \bottomrule
    \end{tabular}
    \label{tab:ablations}
    \vspace{-1.5em}
\end{table}

\subsection{Ablation Study and Analysis}
\label{sec:ablations}

We evaluate the central design choices of~\method~on the Waymo Open Dataset~\cite{sun2020wod} in~\cref{tab:ablations}, following the two challenges of~\cref{sec:intro}.
Addressing the first, without the adversarial critic on camera renderings, rendered image and video quality falls substantially while LiDAR is essentially unchanged, as paired losses alone pull the mode-seeking path back towards the geometry-conditional mean; it is thus the foundation of our approach.
Addressing the second, the LiDAR offsets $(\Delta\boldsymbol{\mu}, \Delta\sigma)$ of~\cref{eq:lidar_offsets} are also relevant: without them, LiDAR quality falls sharply, showing that camera and LiDAR are not fit equally well by one shared Gaussian geometry. The offsets trade slight camera fidelity for much more accurate LiDAR.
We observe that training on regenerated structures occasionally improves visual quality but not substantially; this is likely because regeneration operates only at the fine level $f_{\delta,1}$, where most of the structure is already determined and only surface detail and color can change.
Furthermore, in practice, $\mathbf{z}$ acts as a switch between the two paths of $\Phi_\theta$, with $\mathbf{z}\sim\mathcal{N}(\mathbf{0},\mathbf{I})$ pushing the generated scene towards a single sharp mode of $p(\mathcal{G}\mid\mathcal{M})$, while variation across scenes comes from the structure prior $p(\mathcal{M}\mid c)$.
We provide more detailed ablations, including of the critic design, in the Supplementary Material.

\section{Conclusion}

We present~\method, a multimodal 3D world generator that combines latent-free flow matching for scene structure with a stochastic Gaussian generator for realistic camera and LiDAR rendering, including view-dependent intensity and ray-drop.
Trained through differentiable rendering and a foundation-model critic, \method~learns sensor appearance without reconstructed 3D targets.
Across indoor and outdoor domains, \method~outperforms existing 3D scene and LiDAR generators, approaches the realism of multi-camera video models with higher geometric consistency, and generates scenes up to an order of magnitude faster.
More broadly, \method~demonstrates that high-fidelity multimodal 3D generation can be learned without direct supervision in the target representation, by combining complementary geometric and sensor data.

\section*{Acknowledgements}
Felix Heide was supported by an NSF CAREER Award (2047359), a Packard Foundation Fellowship, a Sloan Research Fellowship, a Sony Young Faculty Award, a Project X Innovation Award, a Amazon Science Research Award, and a Bosch Research Award. Felix Heide is a co-founder of Algolux (now Torc Robotics), Head of AI at Torc Robotics, and a co-founder of Cephia AI.
{
    \small
    \bibliographystyle{ieeenat_fullname}
    \bibliography{main}

\begin{thebibliography}{108}
\providecommand{\natexlab}[1]{#1}
\providecommand{\url}[1]{\texttt{#1}}
\expandafter\ifx\csname urlstyle\endcsname\relax
  \providecommand{\doi}[1]{doi: #1}\else
  \providecommand{\doi}{doi: \begingroup \urlstyle{rm}\Url}\fi

\bibitem[Allshire et~al.(2026)Allshire, Singh, Singh, Rashid, Choi, McAllister,
  Yu, Chen, Huang, Abbeel, Chen, Duan, Isola, Malik, Shentu, Shi, Wu, and
  Kanazawa]{abc2026}
Arthur Allshire, Himanshu~Gaurav Singh, Ritvik Singh, Adam Rashid, Hongsuk
  Choi, David McAllister, Justin Yu, Yiyuan Chen, Huang Huang, Pieter Abbeel,
  Xi Chen, Rocky Duan, Phillip Isola, Jitendra Malik, Fred Shentu, Guanya Shi,
  Philipp Wu, and Angjoo Kanazawa.
\newblock Scalable behavior cloning with open data, training, and evaluation,
  2026.

\bibitem[Asim et~al.(2026)Asim, Wewer, Wimmer, Schiele, and
  Lenssen]{asim2026met3rmeasuringmultiviewconsistency}
Mohammad Asim, Christopher Wewer, Thomas Wimmer, Bernt Schiele, and Jan~Eric
  Lenssen.
\newblock Met3r: Measuring multi-view consistency in generated images, 2026.

\bibitem[Blattmann et~al.(2023)Blattmann, Dockhorn, Kulal, Mendelevitch,
  Kilian, Lorenz, Levi, English, Voleti, Letts,
  et~al.]{blattmann2023stablevideo}
Andreas Blattmann, Tim Dockhorn, Sumith Kulal, Daniel Mendelevitch, Maciej
  Kilian, Dominik Lorenz, Yam Levi, Zion English, Vikram Voleti, Adam Letts,
  et~al.
\newblock Stable video diffusion: Scaling latent video diffusion models to
  large datasets.
\newblock \emph{arXiv preprint arXiv:2311.15127}, 2023.

\bibitem[Caesar et~al.(2020)Caesar, Bankiti, Lang, Vora, Liong, Xu, Krishnan,
  Pan, Baldan, and Beijbom]{nuscenes}
Holger Caesar, Varun Bankiti, Alex~H. Lang, Sourabh Vora, Venice~Erin Liong,
  Qiang Xu, Anush Krishnan, Yu Pan, Giancarlo Baldan, and Oscar Beijbom.
\newblock nuscenes: A multimodal dataset for autonomous driving.
\newblock In \emph{CVPR}, 2020.

\bibitem[Chan et~al.(2022)Chan, Lin, Chan, Nagano, Pan, De~Mello, Gallo,
  Guibas, Tremblay, Khamis, et~al.]{eg3d}
Eric~R Chan, Connor~Z Lin, Matthew~A Chan, Koki Nagano, Boxiao Pan, Shalini
  De~Mello, Orazio Gallo, Leonidas~J Guibas, Jonathan Tremblay, Sameh Khamis,
  et~al.
\newblock Efficient geometry-aware 3d generative adversarial networks.
\newblock In \emph{Proceedings of the IEEE/CVF conference on computer vision
  and pattern recognition}, pages 16123--16133, 2022.

\bibitem[Che et~al.(2026)Che, Ren, Fidler, Wang, Leal-Taix{\'e}, and
  Huang]{che2026lidarverse}
Henry Che, Xuanchi Ren, Sanja Fidler, Shenlong Wang, Laura Leal-Taix{\'e}, and
  Shengyu Huang.
\newblock Into the {LidarVerse}: A real-time unified {LiDAR} world model across
  tasks and sensors, 2026.

\bibitem[Chen et~al.(2025{\natexlab{a}})Chen, Liu, and
  Li]{chen2025trellisworld}
Hanke Chen, Yuan Liu, and Minchen Li.
\newblock Trellisworld: Training-free world generation from object generators.
\newblock \emph{arXiv preprint arXiv:2510.23880}, 2025{\natexlab{a}}.

\bibitem[Chen et~al.(2024)Chen, Wu, Liu, Guo, Ni, Xia, and
  Xia]{chen2024unimlvg}
Rui Chen, Zehuan Wu, Yichen Liu, Yuxin Guo, Jingcheng Ni, Haifeng Xia, and Siyu
  Xia.
\newblock Unimlvg: Unified framework for multi-view long video generation with
  comprehensive control capabilities for autonomous driving.
\newblock \emph{arXiv preprint arXiv:2412.04842}, 2024.

\bibitem[Chen et~al.(2023)Chen, Wang, and Liu]{scenedreamer}
Zhaoxi Chen, Guangcong Wang, and Ziwei Liu.
\newblock Scenedreamer: Unbounded 3d scene generation from 2d image
  collections.
\newblock \emph{IEEE transactions on pattern analysis and machine
  intelligence}, 45\penalty0 (12):\penalty0 15562--15576, 2023.

\bibitem[Chen et~al.(2025{\natexlab{b}})Chen, Yang, Huang, de~Lutio, Esturo,
  Ivanovic, Litany, Gojcic, Fidler, Pavone, Song, and Wang]{chen2025omnire}
Ziyu Chen, Jiawei Yang, Jiahui Huang, Riccardo de Lutio, Janick~Martinez
  Esturo, Boris Ivanovic, Or Litany, Zan Gojcic, Sanja Fidler, Marco Pavone, Li
  Song, and Yue Wang.
\newblock Omnire: Omni urban scene reconstruction.
\newblock In \emph{The Thirteenth International Conference on Learning
  Representations}, 2025{\natexlab{b}}.

\bibitem[Choghari et~al.(2026)Choghari, Kooijmans, Agarwal, Ciftci, Doriwala,
  Weaver, Sivapurapu, Yang, Wolf, Lee, and Mannam]{choghari2026fineart}
Jade Choghari, Pepijn Kooijmans, Mansi Agarwal, Yusuf~Umut Ciftci, Aseem
  Doriwala, Catherine Weaver, Mouli Sivapurapu, Kai Yang, Thomas Wolf, Jackson
  Lee, and Pragna Mannam.
\newblock {FineART}: Fine-grained annotated robotic trajectory dataset and
  vision-language-action model for bimanual manipulation.
\newblock \emph{arXiv preprint arXiv:2609.36416}, 2026.

\bibitem[Dahmani et~al.(2026)Dahmani, Piasco, Bennehar, Rold{\~a}o, Tsishkou,
  Caraffa, Tarel, and Br{\'e}mond]{dahmani2026sem}
Hiba Dahmani, Nathan Piasco, Moussab Bennehar, Luis Rold{\~a}o, Dzmitry
  Tsishkou, Laurent Caraffa, Jean-Philippe Tarel, and Roland Br{\'e}mond.
\newblock Sem-rover: Semantic voxel-guided diffusion for large-scale driving
  scene generation.
\newblock In \emph{European Conference on Computer Vision}, pages 512--529.
  Springer, 2026.

\bibitem[Dai et~al.(2017)Dai, Chang, Savva, Halber, Funkhouser, and
  Nie{\ss}ner]{dai2017oldscannet}
Angela Dai, Angel~X. Chang, Manolis Savva, Maciej Halber, Thomas Funkhouser,
  and Matthias Nie{\ss}ner.
\newblock Scannet: Richly-annotated 3d reconstructions of indoor scenes.
\newblock In \emph{Proc. Computer Vision and Pattern Recognition (CVPR), IEEE},
  2017.

\bibitem[Engstler et~al.(2025)Engstler, Shtedritski, Laina, Rupprecht, and
  Vedaldi]{engstler2025syncity}
Paul Engstler, Aleksandar Shtedritski, Iro Laina, Christian Rupprecht, and
  Andrea Vedaldi.
\newblock Syncity: Training-free generation of 3d worlds.
\newblock In \emph{Proceedings of the IEEE/CVF International Conference on
  Computer Vision}, pages 27585--27595, 2025.

\bibitem[Fang et~al.(2026)Fang, Li, Liang, Zheng, Mao, Liu, Tang, Zhou, and
  Tan]{SpatialGen}
Chuan Fang, Heng Li, Yixu Liang, Jia Zheng, Yongsen Mao, Yuan Liu, Rui Tang,
  Zihan Zhou, and Ping Tan.
\newblock Spatialgen: Layout-guided 3d indoor scene generation.
\newblock In \emph{International Conference on 3D Vision}, 2026.

\bibitem[Fischer et~al.(2024)Fischer, Kulhanek, Bul{\`o}, Porzi, Pollefeys, and
  Kontschieder]{fischer2024dynamic}
Tobias Fischer, Jonas Kulhanek, Samuel~Rota Bul{\`o}, Lorenzo Porzi, Marc
  Pollefeys, and Peter Kontschieder.
\newblock Dynamic 3d gaussian fields for urban areas.
\newblock \emph{arXiv preprint arXiv:2406.03175}, 2024.

\bibitem[Fu et~al.(2021)Fu, Cai, Gao, Zhang, Wang, Li, Zeng, Sun, Jia, Zhao,
  et~al.]{3dfront}
Huan Fu, Bowen Cai, Lin Gao, Ling-Xiao Zhang, Jiaming Wang, Cao Li, Qixun Zeng,
  Chengyue Sun, Rongfei Jia, Binqiang Zhao, et~al.
\newblock 3d-front: 3d furnished rooms with layouts and semantics.
\newblock In \emph{Proceedings of the IEEE/CVF International Conference on
  Computer Vision}, pages 10933--10942, 2021.

\bibitem[Gao et~al.(2023)Gao, Chen, Xie, Hong, Li, Yeung, and
  Xu]{gao2023magicdrive}
Ruiyuan Gao, Kai Chen, Enze Xie, Lanqing Hong, Zhenguo Li, Dit-Yan Yeung, and
  Qiang Xu.
\newblock Magicdrive: Street view generation with diverse 3d geometry control.
\newblock \emph{arXiv preprint arXiv:2310.02601}, 2023.

\bibitem[Gao et~al.(2024{\natexlab{a}})Gao, Chen, Li, Hong, Li, and
  Xu]{gao2024magicdrive3d}
Ruiyuan Gao, Kai Chen, Zhihao Li, Lanqing Hong, Zhenguo Li, and Qiang Xu.
\newblock Magicdrive3d: Controllable 3d generation for any-view rendering in
  street scenes.
\newblock \emph{arXiv preprint arXiv:2405.14475}, 2024{\natexlab{a}}.

\bibitem[Gao et~al.(2024{\natexlab{b}})Gao, Chen, Xiao, Hong, Li, and
  Xu]{gao2024magicdrivedit}
Ruiyuan Gao, Kai Chen, Bo Xiao, Lanqing Hong, Zhenguo Li, and Qiang Xu.
\newblock {MagicDriveDiT}: High-resolution long video generation for autonomous
  driving with adaptive control, 2024{\natexlab{b}}.

\bibitem[Gao et~al.(2024{\natexlab{c}})Gao, Yang, Chen, Chitta, Qiu, Geiger,
  Zhang, and Li]{gao2024vista}
Shenyuan Gao, Jiazhi Yang, Li Chen, Kashyap Chitta, Yihang Qiu, Andreas Geiger,
  Jun Zhang, and Hongyang Li.
\newblock Vista: A generalizable driving world model with high fidelity and
  versatile controllability.
\newblock In \emph{Advances in Neural Information Processing Systems
  (NeurIPS)}, 2024{\natexlab{c}}.

\bibitem[Ge et~al.(2024)Ge, Mahapatra, Parmar, Zhu, and
  Huang]{ge2024contentbiasfrechetvideo}
Songwei Ge, Aniruddha Mahapatra, Gaurav Parmar, Jun-Yan Zhu, and Jia-Bin Huang.
\newblock On the content bias in fr\'echet video distance, 2024.

\bibitem[Geiger et~al.(2012)Geiger, Lenz, and Urtasun]{geiger2012kitti}
Andreas Geiger, Philip Lenz, and Raquel Urtasun.
\newblock Are we ready for autonomous driving? the kitti vision benchmark
  suite.
\newblock In \emph{2012 IEEE conference on computer vision and pattern
  recognition}, pages 3354--3361. IEEE, 2012.

\bibitem[Guo et~al.(2025)Guo, Wu, Xiong, Xu, Zhou, Xu, Xu, Sun, Wang, Chen, Ye,
  Liu, and Wang]{guo2025genesis}
Xiangyu Guo, Zhanqian Wu, Kaixin Xiong, Ziyang Xu, Lijun Zhou, Gangwei Xu,
  Shaoqing Xu, Haiyang Sun, Bing Wang, Guang Chen, Hangjun Ye, Wenyu Liu, and
  Xinggang Wang.
\newblock Genesis: Multimodal driving scene generation with spatio-temporal and
  cross-modal consistency.
\newblock In \emph{Advances in Neural Information Processing Systems}, 2025.

\bibitem[Hartley and Zisserman(2004)]{Hartley2004}
R.~I. Hartley and A. Zisserman.
\newblock \emph{Multiple View Geometry in Computer Vision}.
\newblock Cambridge University Press, ISBN: 0521540518, second edition, 2004.

\bibitem[Hess et~al.(2025)Hess, Lindstr{\"o}m, Fatemi, Petersson, and
  Svensson]{hess2025splatad}
Georg Hess, Carl Lindstr{\"o}m, Maryam Fatemi, Christoffer Petersson, and
  Lennart Svensson.
\newblock Splatad: Real-time lidar and camera rendering with 3d gaussian
  splatting for autonomous driving.
\newblock In \emph{Proceedings of the Computer Vision and Pattern Recognition
  Conference}, pages 11982--11992, 2025.

\bibitem[Ho and Salimans(2022)]{cfg}
Jonathan Ho and Tim Salimans.
\newblock Classifier-free diffusion guidance.
\newblock \emph{arXiv preprint arXiv:2207.12598}, 2022.

\bibitem[Ho et~al.(2020)Ho, Jain, and Abbeel]{ho2020denoising}
Jonathan Ho, Ajay Jain, and Pieter Abbeel.
\newblock Denoising diffusion probabilistic models.
\newblock \emph{Advances in neural information processing systems},
  33:\penalty0 6840--6851, 2020.

\bibitem[Ho et~al.(2022)Ho, Salimans, Gritsenko, Chan, Norouzi, and
  Fleet]{ho2022video}
Jonathan Ho, Tim Salimans, Alexey Gritsenko, William Chan, Mohammad Norouzi,
  and David~J Fleet.
\newblock Video diffusion models.
\newblock \emph{Advances in Neural Information Processing Systems},
  35:\penalty0 8633--8646, 2022.

\bibitem[Hou and Rupprecht(2026)]{hou2026probingcameracontrolvideo}
Chen Hou and Christian Rupprecht.
\newblock Probing into camera control of video models, 2026.

\bibitem[Joshi et~al.(2026)Joshi, Ost, and Heide]{joshi2026worldflow3d}
Amogh Joshi, Julian Ost, and Felix Heide.
\newblock Worldflow3d: Flowing through 3d distributions for unbounded world
  generation.
\newblock In \emph{European Conference on Computer Vision}, pages 517--534.
  Springer, 2026.

\bibitem[Karras et~al.(2024)Karras, Aittala, Kynk\"a\"anniemi, Lehtinen, Aila,
  and Laine]{Karras2024autoguidance}
Tero Karras, Miika Aittala, Tuomas Kynk\"a\"anniemi, Jaakko Lehtinen, Timo
  Aila, and Samuli Laine.
\newblock Guiding a diffusion model with a bad version of itself.
\newblock In \emph{Proc. NeurIPS}, 2024.

\bibitem[Kerbl et~al.(2023)Kerbl, Kopanas, Leimk{\"u}hler, and
  Drettakis]{kerbl3Dgaussians}
Bernhard Kerbl, Georgios Kopanas, Thomas Leimk{\"u}hler, and George Drettakis.
\newblock 3d gaussian splatting for real-time radiance field rendering.
\newblock \emph{ACM Transactions on Graphics}, 42\penalty0 (4), 2023.

\bibitem[Khazatsky et~al.(2024)Khazatsky, Pertsch, Nair, Balakrishna, Dasari,
  Karamcheti, Nasiriany, Srirama, Chen, Ellis, Fagan, Hejna, Itkina, Lepert,
  Ma, Miller, Wu, Belkhale, Dass, Ha, Jain, Lee, Lee, Memmel, Park,
  Radosavovic, Wang, Zhan, Black, Chi, Hatch, Lin, Lu, Mercat, Rehman, Sanketi,
  Sharma, Simpson, Vuong, Walke, Wulfe, Xiao, Yang, Yavary, Zhao, Agia, Baijal,
  Castro, Chen, Chen, Chung, Drake, Foster, Gao, Guizilini, Herrera, Heo, Hsu,
  Hu, Irshad, Jackson, Le, Li, Lin, Lin, Ma, Maddukuri, Mirchandani, Morton,
  Nguyen, O'Neill, Scalise, Seale, Son, Tian, Tran, Wang, Wu, Xie, Yang, Yin,
  Zhang, Bastani, Berseth, Bohg, Goldberg, Gupta, Gupta, Jayaraman, Lim, Malik,
  Martín-Martín, Ramamoorthy, Sadigh, Song, Wu, Yip, Zhu, Kollar, Levine, and
  Finn]{khazatsky2024droid}
Alexander Khazatsky, Karl Pertsch, Suraj Nair, Ashwin Balakrishna, Sudeep
  Dasari, Siddharth Karamcheti, Soroush Nasiriany, Mohan~Kumar Srirama,
  Lawrence~Yunliang Chen, Kirsty Ellis, Peter~David Fagan, Joey Hejna, Masha
  Itkina, Marion Lepert, Yecheng~Jason Ma, Patrick~Tree Miller, Jimmy Wu,
  Suneel Belkhale, Shivin Dass, Huy Ha, Arhan Jain, Abraham Lee, Youngwoon Lee,
  Marius Memmel, Sungjae Park, Ilija Radosavovic, Kaiyuan Wang, Albert Zhan,
  Kevin Black, Cheng Chi, Kyle~Beltran Hatch, Shan Lin, Jingpei Lu, Jean
  Mercat, Abdul Rehman, Pannag~R Sanketi, Archit Sharma, Cody Simpson, Quan
  Vuong, Homer~Rich Walke, Blake Wulfe, Ted Xiao, Jonathan~Heewon Yang, Arefeh
  Yavary, Tony~Z. Zhao, Christopher Agia, Rohan Baijal, Mateo~Guaman Castro,
  Daphne Chen, Qiuyu Chen, Trinity Chung, Jaimyn Drake, Ethan~Paul Foster,
  Jensen Gao, Vitor Guizilini, David~Antonio Herrera, Minho Heo, Kyle Hsu,
  Jiaheng Hu, Muhammad~Zubair Irshad, Donovon Jackson, Charlotte Le, Yunshuang
  Li, Kevin Lin, Roy Lin, Zehan Ma, Abhiram Maddukuri, Suvir Mirchandani,
  Daniel Morton, Tony Nguyen, Abigail O'Neill, Rosario Scalise, Derick Seale,
  Victor Son, Stephen Tian, Emi Tran, Andrew~E. Wang, Yilin Wu, Annie Xie,
  Jingyun Yang, Patrick Yin, Yunchu Zhang, Osbert Bastani, Glen Berseth,
  Jeannette Bohg, Ken Goldberg, Abhinav Gupta, Abhishek Gupta, Dinesh
  Jayaraman, Joseph~J Lim, Jitendra Malik, Roberto Martín-Martín, Subramanian
  Ramamoorthy, Dorsa Sadigh, Shuran Song, Jiajun Wu, Michael~C. Yip, Yuke Zhu,
  Thomas Kollar, Sergey Levine, and Chelsea Finn.
\newblock Droid: A large-scale in-the-wild robot manipulation dataset.
\newblock 2024.

\bibitem[Kupyn et~al.(2026)Kupyn, Uscidda, Gazulla, Manhardt, Tombari, and
  Rupprecht]{kupyn2026epipolargeometryimprovesvideo}
Orest Kupyn, Théo Uscidda, Marta~Tintore Gazulla, Fabian Manhardt, Federico
  Tombari, and Christian Rupprecht.
\newblock Epipolar geometry improves video generation models, 2026.

\bibitem[Lee et~al.(2025)Lee, Han, and Chang]{lee2025nuiscene}
Han-Hung Lee, Qinghong Han, and Angel~X. Chang.
\newblock Nuiscene: Exploring efficient generation of unbounded outdoor scenes.
\newblock In \emph{Proceedings of the IEEE/CVF International Conference on
  Computer Vision (ICCV)}, pages 26509--26518, 2025.

\bibitem[Li et~al.(2025{\natexlab{a}})Li, Guo, Liu, Zou, Ding, Chen, Zhu, Tan,
  Zhang, Wang, et~al.]{li2025uniscene}
Bohan Li, Jiazhe Guo, Hongsi Liu, Yingshuang Zou, Yikang Ding, Xiwu Chen, Hu
  Zhu, Feiyang Tan, Chi Zhang, Tiancai Wang, et~al.
\newblock Uniscene: Unified occupancy-centric driving scene generation.
\newblock In \emph{2025 IEEE/CVF Conference on Computer Vision and Pattern
  Recognition (CVPR)}, pages 11971--11981. IEEE, 2025{\natexlab{a}}.

\bibitem[Li et~al.(2025{\natexlab{b}})Li, Yang, Fang, Yi, Lu, Cen, Xie, Shen,
  and Tian]{worldgrow2025}
Sikuang Li, Chen Yang, Jiemin Fang, Taoran Yi, Jia Lu, Jiazhong Cen, Lingxi
  Xie, Wei Shen, and Qi Tian.
\newblock Worldgrow: Generating infinite 3d world.
\newblock \emph{arXiv preprint arXiv:2510.21682}, 2025{\natexlab{b}}.

\bibitem[Lin et~al.(2025)Lin, Chen, Liew, Chen, Li, Shi, Feng, and
  Kang]{lin2025da3}
Haotong Lin, Sili Chen, Junhao Liew, Donny~Y Chen, Zhenyu Li, Guang Shi, Jiashi
  Feng, and Bingyi Kang.
\newblock Depth anything 3: Recovering the visual space from any views.
\newblock \emph{arXiv preprint arXiv:2511.10647}, 2025.

\bibitem[Lipman et~al.(2023)Lipman, Chen, Ben-Hamu, Nickel, and
  Le]{lipman2022flow}
Yaron Lipman, Ricky~T.Q. Chen, Heli Ben-Hamu, Maximilian Nickel, and Matt Le.
\newblock Flow matching for generative modeling.
\newblock In \emph{11th International Conference on Learning Representations,
  ICLR 2023}, 2023.

\bibitem[Liu et~al.(2026)Liu, Zhang, Shao, and Lu]{liu2026l3dr}
Quan Liu, Xiaoqin Zhang, Ling Shao, and Shijian Lu.
\newblock L3dr: 3d-aware lidar diffusion and rectification.
\newblock \emph{arXiv preprint arXiv:2602.19064}, 2026.

\bibitem[Loshchilov and Hutter(2019)]{Loshchilov_Hutter_2019}
Ilya Loshchilov and Frank Hutter.
\newblock Decoupled weight decay regularization.
\newblock \penalty0 (arXiv:1711.05101), 2019.
\newblock arXiv:1711.05101.

\bibitem[Lu et~al.(2026)Lu, Wang, Wang, Feng, Wang, Chen, Zeng, Zhang, Wang,
  Zha, Wang, Zhao, Zhu, Yang, Xu, Ji, Zhang, Zhang, Peng, Chen, Liu, Yang, and
  Xu]{lu2026helloworldpracticalapplicationsgenerative}
Fan Lu, Hanshi Wang, Zijing Wang, Quan Feng, Zhi Wang, Shijie Chen, Xianming
  Zeng, Yujian Zhang, Jiazhe Wang, Xin Zha, Kai Wang, Zhijie Zhao, Lin Zhu,
  Tianyi Yang, Yucheng Xu, Tao Ji, Haodong Zhang, Zhipeng Zhang, Peixi Peng,
  Guang Chen, Xingliang Liu, Lei Yang, and Jianyun Xu.
\newblock Helloworld: Towards practical applications of generative driving
  world models, 2026.

\bibitem[Lu et~al.(2024{\natexlab{a}})Lu, Huang, Zhang, Yang, and
  Zhang]{lu2023wovogen}
Jiachen Lu, Ze Huang, Jiahui Zhang, Zeyu Yang, and Li Zhang.
\newblock Wovogen: World volume-aware diffusion for controllable multi-camera
  driving scene generation.
\newblock In \emph{European Conference on Computer Vision (ECCV)},
  2024{\natexlab{a}}.

\bibitem[Lu et~al.(2024{\natexlab{b}})Lu, Ren, Yang, Shen, Wu, Gao, Wang, Chen,
  Chen, Fidler, and Huang]{lu2024infinicube}
Yifan Lu, Xuanchi Ren, Jiawei Yang, Tianchang Shen, Zhangjie Wu, Jun Gao, Yue
  Wang, Siheng Chen, Mike Chen, Sanja Fidler, and Jiahui Huang.
\newblock Infinicube: Unbounded and controllable dynamic 3d driving scene
  generation with world-guided video models, 2024{\natexlab{b}}.

\bibitem[Luo et~al.(2025)Luo, Favero, Luo, Jolicoeur-Martineau, and
  Pal]{luo2025jedi}
Ge~Ya Luo, Gian~M Favero, Zhi~Hao Luo, Alexia Jolicoeur-Martineau, and
  Christopher Pal.
\newblock Beyond fvd: An enhanced evaluation metrics for video generation
  distribution quality.
\newblock In \emph{International Conference on Learning Representations}, pages
  66218--66252, 2025.

\bibitem[Meng et~al.(2022)Meng, He, Song, Song, Wu, Zhu, and
  Ermon]{meng2022sdedit}
Chenlin Meng, Yutong He, Yang Song, Jiaming Song, Jiajun Wu, Jun-Yan Zhu, and
  Stefano Ermon.
\newblock {SDE}dit: Guided image synthesis and editing with stochastic
  differential equations.
\newblock In \emph{International Conference on Learning Representations}, 2022.

\bibitem[Meng et~al.(2025)Meng, Li, Nießner, and
  Dai]{meng2024lt3sdlatenttrees3d}
Quan Meng, Lei Li, Matthias Nießner, and Angela Dai.
\newblock Lt3sd: Latent trees for 3d scene diffusion.
\newblock In \emph{Proceedings of the IEEE/CVF Conference on Computer Vision
  and Pattern Recognition (CVPR)}, 2025.

\bibitem[Mildenhall et~al.(2021)Mildenhall, Srinivasan, Tancik, Barron,
  Ramamoorthi, and Ng]{mildenhall2021nerf}
Ben Mildenhall, Pratul~P Srinivasan, Matthew Tancik, Jonathan~T Barron, Ravi
  Ramamoorthi, and Ren Ng.
\newblock Nerf: Representing scenes as neural radiance fields for view
  synthesis.
\newblock \emph{Communications of the ACM}, 65\penalty0 (1):\penalty0 99--106,
  2021.

\bibitem[Moenne-Loccoz et~al.(2024)Moenne-Loccoz, Mirzaei, Perel, de~Lutio,
  Esturo, State, Fidler, Sharp, and Gojcic]{loccoz20243dgrt}
Nicolas Moenne-Loccoz, Ashkan Mirzaei, Or Perel, Riccardo de Lutio,
  Janick~Martinez Esturo, Gavriel State, Sanja Fidler, Nicholas Sharp, and Zan
  Gojcic.
\newblock 3d gaussian ray tracing: Fast tracing of particle scenes.
\newblock \emph{ACM Transactions on Graphics and SIGGRAPH Asia}, 2024.

\bibitem[Nakashima and Kurazume(2024)]{nakashima2024lidar}
Kazuto Nakashima and Ryo Kurazume.
\newblock Lidar data synthesis with denoising diffusion probabilistic models.
\newblock In \emph{2024 IEEE International Conference on Robotics and
  Automation (ICRA)}, pages 14724--14731. IEEE, 2024.

\bibitem[Nakashima et~al.(2025)Nakashima, Liu, Miyawaki, Iwashita, and
  Kurazume]{nakashima2025fast}
Kazuto Nakashima, Xiaowen Liu, Tomoya Miyawaki, Yumi Iwashita, and Ryo
  Kurazume.
\newblock Fast {LiDAR} data generation with rectified flows.
\newblock In \emph{Proceedings of the International Conference on Robotics and
  Automation (ICRA)}, pages 10057--10063, 2025.

\bibitem[{NVIDIA}(2026)]{nvidia2026instantnurec}
{NVIDIA}.
\newblock Instant nurec: Feed-forward 3d gaussian reconstruction for driving
  scene simulation.
\newblock Technical report, NVIDIA, 2026.

\bibitem[NVIDIA et~al.(2025)NVIDIA, Agarwal, Ali, Bala, Balaji, Barker, Cai,
  Chattopadhyay, Chen, Cui, Ding, Dworakowski, Fan, Fenzi, Ferroni, Fidler,
  Fox, Ge, Ge, Gu, Gururani, He, Huang, Huffman, Jannaty, Jin, Kim, Klár, Lam,
  Lan, Leal-Taixe, Li, Li, Lin, Lin, Ling, Liu, Liu, Luo, Ma, Mao, Mo,
  Mousavian, Nah, Niverty, Page, Paschalidou, Patel, Pavao, Ramezanali, Reda,
  Ren, Sabavat, Schmerling, Shi, Stefaniak, Tang, Tchapmi, Tredak, Tseng,
  Varghese, Wang, Wang, Wang, Wang, Wei, Wei, Wu, Xu, Yang, Yen-Chen, Zeng,
  Zeng, Zhang, Zhang, Zhang, Zhao, and
  Zolkowski]{nvidia2025cosmosworldfoundationmodel}
NVIDIA, Niket Agarwal, Arslan Ali, Maciej Bala, Yogesh Balaji, Erik Barker,
  Tiffany Cai, Prithvijit Chattopadhyay, Yongxin Chen, Yin Cui, Yifan Ding,
  Daniel Dworakowski, Jiaojiao Fan, Michele Fenzi, Francesco Ferroni, Sanja
  Fidler, Dieter Fox, Songwei Ge, Yunhao Ge, Jinwei Gu, Siddharth Gururani,
  Ethan He, Jiahui Huang, Jacob Huffman, Pooya Jannaty, Jingyi Jin, Seung~Wook
  Kim, Gergely Klár, Grace Lam, Shiyi Lan, Laura Leal-Taixe, Anqi Li, Zhaoshuo
  Li, Chen-Hsuan Lin, Tsung-Yi Lin, Huan Ling, Ming-Yu Liu, Xian Liu, Alice
  Luo, Qianli Ma, Hanzi Mao, Kaichun Mo, Arsalan Mousavian, Seungjun Nah,
  Sriharsha Niverty, David Page, Despoina Paschalidou, Zeeshan Patel, Lindsey
  Pavao, Morteza Ramezanali, Fitsum Reda, Xiaowei Ren, Vasanth Rao~Naik
  Sabavat, Ed Schmerling, Stella Shi, Bartosz Stefaniak, Shitao Tang, Lyne
  Tchapmi, Przemek Tredak, Wei-Cheng Tseng, Jibin Varghese, Hao Wang, Haoxiang
  Wang, Heng Wang, Ting-Chun Wang, Fangyin Wei, Xinyue Wei, Jay~Zhangjie Wu,
  Jiashu Xu, Wei Yang, Lin Yen-Chen, Xiaohui Zeng, Yu Zeng, Jing Zhang,
  Qinsheng Zhang, Yuxuan Zhang, Qingqing Zhao, and Artur Zolkowski.
\newblock Cosmos world foundation model platform for physical ai, 2025.

\bibitem[{NVIDIA Cosmos Team}(2026)]{nvidia2026cosmos3}
{NVIDIA Cosmos Team}.
\newblock Cosmos 3: Omnimodal world models for physical ai.
\newblock Technical report, 2026.

\bibitem[Ost et~al.(2021)Ost, Mannan, Thuerey, Knodt, and Heide]{ost2021neural}
Julian Ost, Fahim Mannan, Nils Thuerey, Julian Knodt, and Felix Heide.
\newblock Neural scene graphs for dynamic scenes.
\newblock In \emph{Proceedings of the IEEE/CVF Conference on Computer Vision
  and Pattern Recognition}, pages 2856--2865, 2021.

\bibitem[Ost et~al.(2025)Ost, Ramazzina, Joshi, B{\"o}mer, Bijelic, and
  Heide]{lsd3d}
Julian Ost, Andrea Ramazzina, Amogh Joshi, Maximilian B{\"o}mer, Mario Bijelic,
  and Felix Heide.
\newblock Lsd-3d: Large-scale 3d driving scene generation with geometry
  grounding.
\newblock \emph{arXiv preprint arXiv:2508.19204}, 2025.

\bibitem[Pan et~al.(2024)Pan, Barath, Pollefeys, and
  Sch\"{o}nberger]{pan2024glomap}
Linfei Pan, Daniel Barath, Marc Pollefeys, and Johannes~Lutz Sch\"{o}nberger.
\newblock {Global Structure-from-Motion Revisited}.
\newblock In \emph{European Conference on Computer Vision (ECCV)}, 2024.

\bibitem[Patakin et~al.(2026)Patakin, Shirokov, Konushin, and
  Senushkin]{patakin2026unified}
Nikolay Patakin, Arsenii Shirokov, Anton Konushin, and Dmitry Senushkin.
\newblock Unified sensor simulation for autonomous driving.
\newblock \emph{arXiv preprint arXiv:2602.05617}, 2026.

\bibitem[Peebles and Xie(2023)]{dit}
William Peebles and Saining Xie.
\newblock Scalable diffusion models with transformers.
\newblock In \emph{Proceedings of the IEEE/CVF international conference on
  computer vision}, pages 4195--4205, 2023.

\bibitem[Podell et~al.(2023)Podell, English, Lacey, Blattmann, Dockhorn,
  M{\"u}ller, Penna, and Rombach]{podell2023sdxl}
Dustin Podell, Zion English, Kyle Lacey, Andreas Blattmann, Tim Dockhorn, Jonas
  M{\"u}ller, Joe Penna, and Robin Rombach.
\newblock Sdxl: Improving latent diffusion models for high-resolution image
  synthesis.
\newblock \emph{arXiv preprint arXiv:2307.01952}, 2023.

\bibitem[Ran et~al.(2024)Ran, Guizilini, and Wang]{lidar-diffusion}
Haoxi Ran, Vitor Guizilini, and Yue Wang.
\newblock Towards realistic scene generation with lidar diffusion models.
\newblock In \emph{Proceedings of the IEEE/CVF Conference on Computer Vision
  and Pattern Recognition}, pages 14738--14748, 2024.

\bibitem[Ren et~al.(2024{\natexlab{a}})Ren, Huang, Zeng, Museth, Fidler, and
  Williams]{ren2024xcube}
Xuanchi Ren, Jiahui Huang, Xiaohui Zeng, Ken Museth, Sanja Fidler, and Francis
  Williams.
\newblock Xcube: Large-scale 3d generative modeling using sparse voxel
  hierarchies.
\newblock In \emph{Proceedings of the IEEE/CVF Conference on Computer Vision
  and Pattern Recognition}, 2024{\natexlab{a}}.

\bibitem[Ren et~al.(2024{\natexlab{b}})Ren, Lu, Liang, Wu, Ling, Chen, Fidler,
  Williams, and Huang]{ren2024scube}
Xuanchi Ren, Yifan Lu, Hanxue Liang, Jay~Zhangjie Wu, Huan Ling, Mike Chen,
  Sanja Fidler, Francis Williams, and Jiahui Huang.
\newblock Scube: Instant large-scale scene reconstruction using voxsplats.
\newblock In \emph{The Thirty-eighth Annual Conference on Neural Information
  Processing Systems}, 2024{\natexlab{b}}.

\bibitem[Ren et~al.(2025)Ren, Shen, Huang, Ling, Lu, Nimier-David, M{\"u}ller,
  Keller, Fidler, and Gao]{ren2025gen3c}
Xuanchi Ren, Tianchang Shen, Jiahui Huang, Huan Ling, Yifan Lu, Merlin
  Nimier-David, Thomas M{\"u}ller, Alexander Keller, Sanja Fidler, and Jun Gao.
\newblock Gen3c: 3d-informed world-consistent video generation with precise
  camera control.
\newblock In \emph{Proceedings of the Computer Vision and Pattern Recognition
  Conference}, pages 6121--6132, 2025.

\bibitem[Roessle et~al.(2024)Roessle, M{\"u}ller, Porzi, Rota~Bul{\`o},
  Kontschieder, Dai, and Nie{\ss}ner]{roessle2024l3dg}
Barbara Roessle, Norman M{\"u}ller, Lorenzo Porzi, Samuel Rota~Bul{\`o}, Peter
  Kontschieder, Angela Dai, and Matthias Nie{\ss}ner.
\newblock L3dg: Latent 3d gaussian diffusion.
\newblock In \emph{SIGGRAPH Asia 2024 Conference Papers}, pages 1--11, 2024.

\bibitem[Rombach et~al.(2022)Rombach, Blattmann, Lorenz, Esser, and
  Ommer]{rombach2022high}
Robin Rombach, Andreas Blattmann, Dominik Lorenz, Patrick Esser, and Bj{\"o}rn
  Ommer.
\newblock High-resolution image synthesis with latent diffusion models.
\newblock In \emph{Proceedings of the IEEE/CVF conference on computer vision
  and pattern recognition}, pages 10684--10695, 2022.

\bibitem[Sch\"{o}nberger and Frahm(2016)]{schoenberger2016sfm}
Johannes~Lutz Sch\"{o}nberger and Jan-Michael Frahm.
\newblock Structure-from-motion revisited.
\newblock In \emph{Conference on Computer Vision and Pattern Recognition
  (CVPR)}, 2016.

\bibitem[Sch\"{o}nberger et~al.(2016)Sch\"{o}nberger, Zheng, Pollefeys, and
  Frahm]{schoenberger2016mvs}
Johannes~Lutz Sch\"{o}nberger, Enliang Zheng, Marc Pollefeys, and Jan-Michael
  Frahm.
\newblock Pixelwise view selection for unstructured multi-view stereo.
\newblock In \emph{European Conference on Computer Vision (ECCV)}, 2016.

\bibitem[Shen et~al.(2026)Shen, Bahmani, He, Srinivasan, Cao, Ren, Li, Wang,
  Sharp, Gojcic, Fidler, Huang, Ling, Gao, and Ren]{shen2026lyra2}
Tianchang Shen, Sherwin Bahmani, Kai He, Sangeetha~Grama Srinivasan, Tianshi
  Cao, Jiawei Ren, Ruilong Li, Zian Wang, Nicholas Sharp, Zan Gojcic, Sanja
  Fidler, Jiahui Huang, Huan Ling, Jun Gao, and Xuanchi Ren.
\newblock Lyra 2.0: Explorable generative 3d worlds.
\newblock \emph{arXiv preprint arXiv:2604.13036}, 2026.

\bibitem[Siméoni et~al.(2025)Siméoni, Vo, Seitzer, Baldassarre, Oquab, Jose,
  Khalidov, Szafraniec, Yi, Ramamonjisoa, Massa, Haziza, Wehrstedt, Wang,
  Darcet, Moutakanni, Sentana, Roberts, Vedaldi, Tolan, Brandt, Couprie,
  Mairal, Jégou, Labatut, and Bojanowski]{siméoni2025dinov3}
Oriane Siméoni, Huy~V. Vo, Maximilian Seitzer, Federico Baldassarre, Maxime
  Oquab, Cijo Jose, Vasil Khalidov, Marc Szafraniec, Seungeun Yi, Michaël
  Ramamonjisoa, Francisco Massa, Daniel Haziza, Luca Wehrstedt, Jianyuan Wang,
  Timothée Darcet, Théo Moutakanni, Leonel Sentana, Claire Roberts, Andrea
  Vedaldi, Jamie Tolan, John Brandt, Camille Couprie, Julien Mairal, Hervé
  Jégou, Patrick Labatut, and Piotr Bojanowski.
\newblock Dinov3, 2025.

\bibitem[Stein et~al.(2023)Stein, Cresswell, Hosseinzadeh, Sui, Ross,
  Villecroze, Liu, Caterini, Taylor, and Loaiza-Ganem]{stein2023exposing}
George Stein, Jesse Cresswell, Rasa Hosseinzadeh, Yi Sui, Brendan Ross,
  Valentin Villecroze, Zhaoyan Liu, Anthony~L Caterini, Eric Taylor, and
  Gabriel Loaiza-Ganem.
\newblock Exposing flaws of generative model evaluation metrics and their
  unfair treatment of diffusion models.
\newblock \emph{Advances in Neural Information Processing Systems},
  36:\penalty0 3732--3784, 2023.

\bibitem[Sun et~al.(2020)Sun, Kretzschmar, Dotiwalla, Chouard, Patnaik, Tsui,
  Guo, Zhou, Chai, Caine, Vasudevan, Han, Ngiam, Zhao, Timofeev, Ettinger,
  Krivokon, Gao, Joshi, Zhang, Shlens, Chen, and Anguelov]{sun2020wod}
Pei Sun, Henrik Kretzschmar, Xerxes Dotiwalla, Aurelien Chouard, Vijaysai
  Patnaik, Paul Tsui, James Guo, Yin Zhou, Yuning Chai, Benjamin Caine, Vijay
  Vasudevan, Wei Han, Jiquan Ngiam, Hang Zhao, Aleksei Timofeev, Scott
  Ettinger, Maxim Krivokon, Amy Gao, Aditya Joshi, Yu Zhang, Jonathon Shlens,
  Zhifeng Chen, and Dragomir Anguelov.
\newblock Scalability in perception for autonomous driving: Waymo open dataset.
\newblock In \emph{Proceedings of the IEEE/CVF Conference on Computer Vision
  and Pattern Recognition (CVPR)}, 2020.

\bibitem[Tang et~al.(2025)Tang, Ma, Zhou, Wang, Yan, Zhang, Zhan, Jia, Lang,
  Bian, et~al.]{tang2025omnigen}
Tao Tang, Enhui Ma, Xia Zhou, Letian Wang, Tianyi Yan, Xueyang Zhang, Kun Zhan,
  Peng Jia, Xianpeng Lang, Jia-Wang Bian, et~al.
\newblock Omnigen: Unified multimodal sensor generation for autonomous driving.
\newblock In \emph{Proceedings of the 33rd ACM International Conference on
  Multimedia}, pages 9365--9374, 2025.

\bibitem[Team et~al.(2025)Team, Zhu, Wang, Zhou, Chang, Zhou, Li, Chen, Shen,
  Pang, et~al.]{team2025aether}
Aether Team, Haoyi Zhu, Yifan Wang, Jianjun Zhou, Wenzheng Chang, Yang Zhou,
  Zizun Li, Junyi Chen, Chunhua Shen, Jiangmiao Pang, et~al.
\newblock Aether: Geometric-aware unified world modeling.
\newblock \emph{arXiv preprint arXiv:2503.18945}, 2025.

\bibitem[{Team HY-World}(2026)]{hyworld2026}
{Team HY-World}.
\newblock Hy-world 2.0: A multi-modal world model for reconstructing,
  generating, and simulating 3d worlds.
\newblock \emph{arXiv preprint arXiv:2604.14268}, 2026.

\bibitem[Tonderski et~al.(2023)Tonderski, Lindstr{\"o}m, Hess, Ljungbergh,
  Svensson, and Petersson]{tonderski2023neurad}
Adam Tonderski, Carl Lindstr{\"o}m, Georg Hess, William Ljungbergh, Lennart
  Svensson, and Christoffer Petersson.
\newblock Neurad: Neural rendering for autonomous driving.
\newblock \emph{arXiv preprint arXiv:2311.15260}, 2023.

\bibitem[Turki et~al.(2026)Turki, Wu, Kang, Martinez~Esturo, Huang, Li, Gojcic,
  and de~Lutio]{turki2026simuli}
Haithem Turki, Qi Wu, Xin Kang, Janick Martinez~Esturo, Shengyu Huang, Ruilong
  Li, Zan Gojcic, and Riccardo de Lutio.
\newblock Simuli: Real-time lidar and camera simulation with unscented
  transforms.
\newblock In \emph{International Conference on Learning Representations}, pages
  95374--95387, 2026.

\bibitem[Unterthiner et~al.(2019)Unterthiner, van Steenkiste, Kurach, Marinier,
  Michalski, and Gelly]{unterthiner2019accurategenerativemodelsvideo}
Thomas Unterthiner, Sjoerd van Steenkiste, Karol Kurach, Raphael Marinier,
  Marcin Michalski, and Sylvain Gelly.
\newblock Towards accurate generative models of video: A new metric \&
  challenges, 2019.

\bibitem[Vahdat et~al.(2022)Vahdat, Williams, Gojcic, Litany, Fidler, Kreis,
  et~al.]{lion}
Arash Vahdat, Francis Williams, Zan Gojcic, Or Litany, Sanja Fidler, Karsten
  Kreis, et~al.
\newblock Lion: Latent point diffusion models for 3d shape generation.
\newblock \emph{Advances in Neural Information Processing Systems},
  35:\penalty0 10021--10039, 2022.

\bibitem[von L{\"u}tzow et~al.(2026)von L{\"u}tzow, R{\"o}{\ss}le, Schmid, and
  Nie{\ss}ner]{vonluetzow2026gaussiangpt}
Nicolas von L{\"u}tzow, Barbara R{\"o}{\ss}le, Katharina Schmid, and Matthias
  Nie{\ss}ner.
\newblock Gaussiangpt: Towards autoregressive 3d gaussian scene generation.
\newblock In \emph{European Conference on Computer Vision (ECCV)}, 2026.

\bibitem[Wan et~al.(2025)Wan, Wang, Ai, Wen, Mao, Xie, Chen, Yu, Zhao, Yang,
  et~al.]{wan2025wan}
Team Wan, Ang Wang, Baole Ai, Bin Wen, Chaojie Mao, Chen-Wei Xie, Di Chen,
  Feiwu Yu, Haiming Zhao, Jianxiao Yang, et~al.
\newblock Wan: Open and advanced large-scale video generative models.
\newblock \emph{arXiv preprint arXiv:2503.20314}, 2025.

\bibitem[Wang et~al.(2025{\natexlab{a}})Wang, Chen, Karaev, Vedaldi, Rupprecht,
  and Novotny]{wang2025vggt}
Jianyuan Wang, Minghao Chen, Nikita Karaev, Andrea Vedaldi, Christian
  Rupprecht, and David Novotny.
\newblock Vggt: Visual geometry grounded transformer.
\newblock In \emph{2025 IEEE/CVF Conference on Computer Vision and Pattern
  Recognition (CVPR)}, pages 5294--5306. IEEE, 2025{\natexlab{a}}.

\bibitem[Wang et~al.(2023)Wang, Zhu, Huang, Chen, and Lu]{wang2023drivedreamer}
Xiaofeng Wang, Zheng Zhu, Guan Huang, Xinze Chen, and Jiwen Lu.
\newblock Drivedreamer: Towards real-world-driven world models for autonomous
  driving.
\newblock \emph{arXiv preprint arXiv:2309.09777}, 2023.

\bibitem[Wang et~al.(2025{\natexlab{b}})Wang, Zhou, Zhu, Chang, Zhou, Li, Chen,
  Pang, Shen, and He]{wang2025pi3}
Yifan Wang, Jianjun Zhou, Haoyi Zhu, Wenzheng Chang, Yang Zhou, Zizun Li, Junyi
  Chen, Jiangmiao Pang, Chunhua Shen, and Tong He.
\newblock {$\pi^3$}: Permutation-equivariant visual geometry learning.
\newblock \emph{arXiv preprint arXiv:2507.13347}, 2025{\natexlab{b}}.

\bibitem[Wilson et~al.(2023)Wilson, Qi, Agarwal, Lambert, Singh, Khandelwal,
  Pan, Kumar, Hartnett, Pontes, et~al.]{wilson2023argoverse}
Benjamin Wilson, William Qi, Tanmay Agarwal, John Lambert, Jagjeet Singh,
  Siddhesh Khandelwal, Bowen Pan, Ratnesh Kumar, Andrew Hartnett,
  Jhony~Kaesemodel Pontes, et~al.
\newblock Argoverse 2: Next generation datasets for self-driving perception and
  forecasting.
\newblock \emph{arXiv preprint arXiv:2301.00493}, 2023.

\bibitem[{World Labs}(2025)]{worldlabs2025marble}
{World Labs}.
\newblock Marble: A multimodal world model.
\newblock \url{https://worldlabs.ai}, 2025.
\newblock Accessed: 2026-11-15.

\bibitem[Wu et~al.(2024{\natexlab{a}})Wu, Li, Yan, Shang, Sun, Wang, Cui, Liu,
  Sato, Li, et~al.]{wu2024blockfusion}
Zhennan Wu, Yang Li, Han Yan, Taizhang Shang, Weixuan Sun, Senbo Wang, Ruikai
  Cui, Weizhe Liu, Hiroyuki Sato, Hongdong Li, et~al.
\newblock Blockfusion: Expandable 3d scene generation using latent tri-plane
  extrapolation.
\newblock \emph{ACM Transactions on Graphics (ToG)}, 43\penalty0 (4):\penalty0
  1--17, 2024{\natexlab{a}}.

\bibitem[Wu et~al.(2024{\natexlab{b}})Wu, Ni, Wang, Guo, Chen, Lu, Dai, and
  Xiong]{wu2024holodrive}
Zehuan Wu, Jingcheng Ni, Xiaodong Wang, Yuxin Guo, Rui Chen, Lewei Lu, Jifeng
  Dai, and Yuwen Xiong.
\newblock Holodrive: Holistic 2d-3d multi-modal street scene generation for
  autonomous driving.
\newblock \emph{arXiv preprint arXiv:2412.01407}, 2024{\natexlab{b}}.

\bibitem[Xiang et~al.(2025)Xiang, Lv, Xu, Deng, Wang, Zhang, Chen, Tong, and
  Yang]{xiang2024trellis}
Jianfeng Xiang, Zelong Lv, Sicheng Xu, Yu Deng, Ruicheng Wang, Bowen Zhang,
  Dong Chen, Xin Tong, and Jiaolong Yang.
\newblock Structured 3d latents for scalable and versatile 3d generation.
\newblock In \emph{Proceedings of the IEEE/CVF conference on computer vision
  and pattern recognition}, pages 21469--21480, 2025.

\bibitem[Xie et~al.(2024)Xie, Chen, Hong, and Liu]{xie2024citydreamer}
Haozhe Xie, Zhaoxi Chen, Fangzhou Hong, and Ziwei Liu.
\newblock Citydreamer: Compositional generative model of unbounded 3d cities.
\newblock In \emph{Proceedings of the IEEE/CVF conference on computer vision
  and pattern recognition}, pages 9666--9675, 2024.

\bibitem[Xie et~al.(2025{\natexlab{a}})Xie, Chen, Hong, and
  Liu]{xie2025gaussiancity}
Haozhe Xie, Zhaoxi Chen, Fangzhou Hong, and Ziwei Liu.
\newblock Generative gaussian splatting for unbounded 3{D} city generation.
\newblock In \emph{CVPR}, 2025{\natexlab{a}}.

\bibitem[Xie et~al.(2025{\natexlab{b}})Xie, Xu, Peng, Zhao, Ho, Pham, Ding,
  Tomizuka, and Zhan]{xie2025x}
Yichen Xie, Chenfeng Xu, Chensheng Peng, Shuqi Zhao, Nhat Ho, Alexander Pham,
  Mingyu Ding, Masayoshi Tomizuka, and Wei Zhan.
\newblock X-drive: Cross-modality consistent multi-sensor data synthesis for
  driving scenarios.
\newblock In \emph{International Conference on Learning Representations}, pages
  49268--49284, 2025{\natexlab{b}}.

\bibitem[Yan et~al.(2024)Yan, Lin, Zhou, Wang, Sun, Zhan, Lang, Zhou, and
  Peng]{yan2024street}
Yunzhi Yan, Haotong Lin, Chenxu Zhou, Weijie Wang, Haiyang Sun, Kun Zhan,
  Xianpeng Lang, Xiaowei Zhou, and Sida Peng.
\newblock Street gaussians for modeling dynamic urban scenes.
\newblock In \emph{ECCV}, 2024.

\bibitem[Yang et~al.(2025{\natexlab{a}})Yang, Huang, Chen, Wang, Li, You, Igl,
  Sharma, Karkus, Xu, Ivanovic, Wang, and Pavone]{yang2025storm}
Jiawei Yang, Jiahui Huang, Yuxiao Chen, Yan Wang, Boyi Li, Yurong You,
  Maximilian Igl, Apoorva Sharma, Peter Karkus, Danfei Xu, Boris Ivanovic, Yue
  Wang, and Marco Pavone.
\newblock Storm: Spatio-temporal reconstruction model for large-scale outdoor
  scenes.
\newblock \emph{arXiv preprint arXiv:2501.00602}, 2025{\natexlab{a}}.

\bibitem[Yang et~al.(2023{\natexlab{a}})Yang, Du, Ghasemipour, Tompson,
  Schuurmans, and Abbeel]{yang2023unisim}
Mengjiao Yang, Yilun Du, Kamyar Ghasemipour, Jonathan Tompson, Dale Schuurmans,
  and Pieter Abbeel.
\newblock Learning interactive real-world simulators.
\newblock \emph{arXiv preprint arXiv:2310.06114}, 2023{\natexlab{a}}.

\bibitem[Yang et~al.(2023{\natexlab{b}})Yang, Yang, Guo, Xiong, Wang, and
  Liao]{yang2023urbangiraffe}
Yuanbo Yang, Yifei Yang, Hanlei Guo, Rong Xiong, Yue Wang, and Yiyi Liao.
\newblock Urbangiraffe: Representing urban scenes as compositional generative
  neural feature fields.
\newblock In \emph{Proceedings of the IEEE/CVF International Conference on
  Computer Vision}, pages 9199--9210, 2023{\natexlab{b}}.

\bibitem[Yang et~al.(2025{\natexlab{b}})Yang, Liang, Mei, Ma, Liu, and
  Lee]{yang2025xscene}
Yu Yang, Alan Liang, Jianbiao Mei, Yukai Ma, Yong Liu, and Gim~Hee Lee.
\newblock X-scene: Large-scale driving scene generation with high fidelity and
  flexible controllability.
\newblock \emph{arXiv preprint arXiv:2506.13558}, 2025{\natexlab{b}}.

\bibitem[Yang et~al.(2024)Yang, Teng, Zheng, Ding, Huang, Xu, Yang, Hong,
  Zhang, Feng, et~al.]{yang2024cogvideox}
Zhuoyi Yang, Jiayan Teng, Wendi Zheng, Ming Ding, Shiyu Huang, Jiazheng Xu,
  Yuanming Yang, Wenyi Hong, Xiaohan Zhang, Guanyu Feng, et~al.
\newblock Cogvideox: Text-to-video diffusion models with an expert transformer.
\newblock \emph{arXiv preprint arXiv:2408.06072}, 2024.

\bibitem[Yang et~al.(2025{\natexlab{c}})Yang, Ge, Li, Chen, Li, An, Kang, Xue,
  Xu, Yin, Li, Liu, Wang, Guo, and Zhou]{yang2025matrix3d}
Zhongqi Yang, Wenhang Ge, Yuqi Li, Jiaqi Chen, Haoyuan Li, Mengyin An, Fei
  Kang, Hua Xue, Baixin Xu, Yuyang Yin, Eric Li, Yang Liu, Yikai Wang,
  Hao-Xiang Guo, and Yahui Zhou.
\newblock Matrix-3d: Omnidirectional explorable 3d world generation.
\newblock \emph{arXiv preprint arXiv:2508.08086}, 2025{\natexlab{c}}.

\bibitem[Yeshwanth et~al.(2023)Yeshwanth, Liu, Nie{\ss}ner, and
  Dai]{yeshwanth2023scannet}
Chandan Yeshwanth, Yueh-Cheng Liu, Matthias Nie{\ss}ner, and Angela Dai.
\newblock Scannet++: A high-fidelity dataset of 3d indoor scenes.
\newblock In \emph{Proceedings of the IEEE/CVF International Conference on
  Computer Vision}, pages 12--22, 2023.

\bibitem[Yu et~al.(2024{\natexlab{a}})Yu, Duan, Herrmann, Freeman, and
  Wu]{yu2024wonderworld}
Hong-Xing Yu, Haoyi Duan, Charles Herrmann, William~T Freeman, and Jiajun Wu.
\newblock Wonderworld: Interactive 3d scene generation from a single image.
\newblock \emph{arXiv preprint arXiv:2406.09394}, 2024{\natexlab{a}}.

\bibitem[Yu et~al.(2024{\natexlab{b}})Yu, Duan, Hur, Sargent, Rubinstein,
  Freeman, Cole, Sun, Snavely, Wu, et~al.]{yu2024wonderjourney}
Hong-Xing Yu, Haoyi Duan, Junhwa Hur, Kyle Sargent, Michael Rubinstein,
  William~T Freeman, Forrester Cole, Deqing Sun, Noah Snavely, Jiajun Wu,
  et~al.
\newblock Wonderjourney: Going from anywhere to everywhere.
\newblock In \emph{Proceedings of the IEEE/CVF Conference on Computer Vision
  and Pattern Recognition}, pages 6658--6667, 2024{\natexlab{b}}.

\bibitem[Zhang et~al.(2018)Zhang, Isola, Efros, Shechtman, and
  Wang]{zhang2018perceptual}
Richard Zhang, Phillip Isola, Alexei~A Efros, Eli Shechtman, and Oliver Wang.
\newblock The unreasonable effectiveness of deep features as a perceptual
  metric.
\newblock In \emph{CVPR}, 2018.

\bibitem[Zhang et~al.(2024)Zhang, Gong, Xiong, Ye, Li, Tan, Wang, Huang, Wu,
  and Wang]{zhang2024bevworld}
Yumeng Zhang, Shi Gong, Kaixin Xiong, Xiaoqing Ye, Xiaofan Li, Xiao Tan, Fan
  Wang, Jizhou Huang, Hua Wu, and Haifeng Wang.
\newblock Bevworld: A multimodal world simulator for autonomous driving via
  scene-level bev latents.
\newblock \emph{arXiv preprint arXiv:2407.05679}, 2024.

\bibitem[Zhang et~al.(2026)Zhang, Wu, Yang, Fan, Li, Zhang, Huang, Wang, and
  Zhao]{zhang2026utonia}
Yujia Zhang, Xiaoyang Wu, Yunhan Yang, Xianzhe Fan, Han Li, Yuechen Zhang,
  Zehao Huang, Naiyan Wang, and Hengshuang Zhao.
\newblock Utonia: Toward one encoder for all point clouds.
\newblock \emph{arXiv preprint arXiv:2603.03283}, 2026.

\bibitem[Zhu et~al.(2026)Zhu, Wu, Zhu, Zhou, Sun, Wang, Ma, Chen, Ye, Xie,
  et~al.]{zhu2026worldsplat}
Ziyue Zhu, Zhanqian Wu, Zhenxin Zhu, Lijun Zhou, Haiyang Sun, Bing Wang, Kun
  Ma, Guang Chen, Hangjun Ye, Jin Xie, et~al.
\newblock Worldsplat: Gaussian-centric feed-forward 4d scene generation for
  autonomous driving.
\newblock In \emph{International Conference on Learning Representations}, pages
  68258--68277, 2026.

\bibitem[Zyrianov et~al.(2025)Zyrianov, Che, Liu, and
  Wang]{zyrianov2025lidardm}
Vlas Zyrianov, Henry Che, Zhijian Liu, and Shenlong Wang.
\newblock Lidardm: Generative lidar simulation in a generated world.
\newblock In \emph{2025 IEEE International Conference on Robotics and
  Automation (ICRA)}, pages 6055--6062. IEEE, 2025.

\end{thebibliography}
}

\end{document}